%% file: arxiv.tex
\documentclass[runningheads]{llncs}
\usepackage[T1]{fontenc}
\usepackage{float}
\usepackage{graphicx}
\usepackage[utf8]{inputenc}
\usepackage{booktabs}
\usepackage{amssymb}
\usepackage{tabularx}
\usepackage{tikz}
\usetikzlibrary{positioning,fit,arrows.meta,backgrounds,calc}
\usepackage{comment}
\usepackage{subcaption}
\usepackage[dvipsnames]{xcolor} 
\usepackage{booktabs}
\usepackage[most]{tcolorbox}
\usepackage{xcolor}
\usepackage{caption}
\usepackage{subcaption}

\newcommand{\etal}{{\textit{et al.}}}

\begin{document}
\title{Understanding the Evolution of Quantum Circuits via Agentic Systems}
\titlerunning{Understanding Evolutionary Processes via Agentic Systems}

% \author{Anonymous Authors}
% \institute{}

\author{Devroop Kar\inst{1}, Travis Desell\inst{1}}

\authorrunning{D. Kar, T. Desell}

\institute{Golisano College of Computing and Information Sciences, Rochester Institute
of Technology, Rochester, NY 14623, USA \\
\email{\{dk7405,tjdvse\}@rit.edu}\\
}

\maketitle              % typeset the header of the contribution
\begin{abstract}
\input{00-abstract}

\end{abstract}

\input{01-introduction}
\input{02-related_work}
\input{03-methodology}

\input{04-architecture}
\input{05-datasets}
\input{06-results}
\input{07-conclusion}

\section*{Acknowledgments}
This research is partially supported by a gift from Lenovo, and used CPU resources provided by Research Computing at Rochester Institute of Technology, and we thank the team for their support~\cite{rit-rc-services}.

\subsubsection*{Statement of contributions.} A.B. designed the components for the problem. A.B and C.D. ran experiments, analysed the results and compiled the first draft. A.B supervised the work and revised the paper. All authors approved the final version and take full responsibility for its content.

\subsubsection*{Use of AI tools.} Claude Opus 5.5 was used to help design the archive, dashboard and MCP server; and was used to generate results for the case studies as examining the use of agents to help understand evolutionary processes was part of the point of the paper. All generated software and results were reviewed and checked by the authors.


\bibliographystyle{splncs04}
\bibliography{99-refs,references_merged, refs_ppsn}

\clearpage
\appendix
\input{08-appendix}

% % \bibliography{neat}
% \bibitem{Hebb1949} 
% Hebb, D. O. (1949). \textit{The Organization of Behavior}. Wiley.

% \bibitem{Abbott2000}
% Abbott, L. F., \& Nelson, S. B. (2000). Synaptic plasticity: taming the beast. 
% \textit{Nature Neuroscience}, 3(11), 1178–1183. (PMID: 11074343)

% \bibitem{Turrigiano1998}
% Turrigiano, G. G., Leslie, K. R., Desai, N. S., Rutherford, L. C., \& Nelson, S. B. (1998).
% Activity-dependent scaling of quantal amplitude in neocortical neurons.
% \textit{Neuron}, 21(2), 289–298. (PMID: 9728914)

% \bibitem{Turrigiano2012}
% Turrigiano, G. G. (2012). Homeostatic synaptic plasticity: local and global mechanisms for stabilizing neuronal function.
% \textit{Cold Spring Harbor Perspectives in Biology}, 4(1), a005736. (PMID: 22086977)

% \bibitem{Zenke2017}
% Zenke, F., Gerstner, W., \& Ganguli, S. (2017). The temporal paradox of Hebbian learning and homeostatic plasticity.
% \textit{Current Opinion in Neurobiology}, 43, 166–176. (PMID: 28190698)

% \bibitem{Frankle2019}
% Frankle, J., \& Carbin, M. (2019). The Lottery Ticket Hypothesis: Finding Sparse, Trainable Neural Networks.
% In: \textit{International Conference on Learning Representations (ICLR)}.

% \bibitem{Mocanu2018}
% Mocanu, D. C., et al. (2018). Sparse evolutionary training: finding trainable sparse neural networks.
% \textit{Nature Communications}, 9(1), 2383. (PMID: 29915291)

% \bibitem{Gale2019}
% Gale, T., Elsen, E., \& Hooker, S. (2019). The state of sparsity in deep neural networks.
% arXiv:1902.09574.

% \end{thebibliography}
\end{document}

%% file: 00-abstract.tex
Evolutionary quantum architecture search can discover parameterized quantum circuits that outperform hand-designed templates, yet the search process itself remains largely opaque. A single run of EXAQC (Evolutionary eXploration of Quantum Circuits) generates thousands of genomes, each with a lineage, the mutation or crossover operator that produced it, and a full record of its fitness evaluations. In practice, this record is reduced to best-fitness curves and a handful of final circuits, and deeper questions are answered with one-off analysis scripts. These questions include which operators yield improvements, which gate structures recur, and whether a structural change caused a fitness gain. We propose treating the evolutionary record as a first-class, queryable artifact. We present a compact storage layer that persists each EXAQC experiment in a single SQLite database, and we empirically compare serialization and archival formats for genome payloads. On top of this layer, a Model Context Protocol (MCP) server exposes typed analysis tools for fitness and progress summaries, gate statistics, operator insertion rates, lineage traversal, genome and run comparison, and guarded SQL. Large language model agents can chain these tools into multi-step investigations, and researchers can verify each step. Through case studies, we show that agent-driven analysis reveals operator effectiveness, recurring entanglement patterns, and lineage dynamics that summary metrics miss. The result is a reusable interface which can significantly speed up the analysis and understanding of evolutionary quantum circuit design.  The design methodology we present is also generic, and can easily be applied to any type of evolutionary search for similar benefits.

\keywords{Quantum Architecture Search, Parameterized Quantum Circuits, Evolutionary Algorithms, Model Context Protocol, LLM agents}

%% file: 01-introduction.tex
\section{Introduction}
\label{sec:introduction}

Final fitness tells us how well an evolutionary run ended. It leaves open questions about how the run got there: which operators produced improvements, which parents contributed to the best solution, how that solution changed along its lineage, and for cellular and island based approaches how did population topology effect progress. These questions are especially relevant when two search configurations achieve a similar final fitness but follow different paths. Previous studies of evolved memory structures~\cite{ororbia2019investigating,desell2019empirical}, weight inheritance~\cite{lyu2021experimental}, and mutation operators in circuit synthesis~\cite{kolle2025evaluating} show what a closer analysis can reveal. However, answering these types of questions typically requires writing a non-insignificant amount of code to analyze records from experimental results.

A problem in EXAQC~\cite{kar2026investigating}, a neuroevolution framework that searches over the structure and parameters of quantum circuits, motivates this work. In our island-based experiments, final fitness showed no statistically detectable differences among the tested topologies. The lineages told us something else about the search: the best circuits from fully connected populations drew ancestry from more islands than those from ring or star populations. Finding this pattern required tracing parent links and identifying the islands that produced the ancestors of each run's best circuit.

To make such analyses reusable, we extended EXAQC to store each of its runs in SQLite archives~\cite{sqlite} that record evaluated genomes, their parents, the operators applied to them, their fitness measurements, and changes in population membership. This enabled the creation of a dashboard and a Model Context Protocol (MCP) server~\cite{mcp} that connect to these archives and share the same analysis code. This enables agents to use the server's tools to investigate runs, trace lineages, and compare results across runs. Researchers can then check the resulting claims against the underlying run and genome records.

This paper makes three contributions:
\begin{enumerate}
    \item A queryable record of evolutionary search that supports the reconstruction of genome ancestry and population membership.
    \item A shared analysis layer for researchers and agents, with measurements of storage cost, query latency, and tool response size.
    \item Case studies showing how lineage analysis distinguishes island topologies with similar final fitness, and how conclusions about variation operators depend on the outcome being measured.
\end{enumerate}

%% file: 02-related_work.tex
\section{Related Work}
\label{sec:related_work}

\paragraph{\textbf{Analyzing evolutionary search.}} Prior studies have examined how evolution builds and retains memory structures~\cite{ororbia2019investigating,desell2019empirical}, how weight inheritance affects neuroevolution~\cite{lyu2021experimental}, and how island repopulation shapes search~\cite{lyu2021improving,thakur2023efficient}. In quantum circuit synthesis, K\"olle  \etal ~\cite{kolle2025evaluating} used controlled ablations to study the effect of mutation operators. An ablation tests what happens when an operator is changed or removed. Run records answer a complementary question: how often an operator produced accepted offspring, improved on a parent, or set a new global best under the configuration actually used. These outcomes capture different aspects of search and can lead to different conclusions about the same operator.

\paragraph{\textbf{Evolutionary quantum architecture search.}} The architecture of a parameterized quantum circuit affects what it can represent and how easily it can be trained~\cite{sim2019expressibility,hubregtsen2021evaluation,schuld2021effect,mcclean2018barren,cerezo2021cost}. Quantum architecture search automates circuit design through methods such as supernet sampling~\cite{du2022quantum}, differentiable search~\cite{zhang2022differentiable,wu2023quantumdarts}, and evolutionary optimization~\cite{ding2022evolutionary,ding2023multi,li2023eqnas,sunkel2025quantum}. QNEAT~\cite{giovagnoli2023qneat} adapts NEAT-style topology evolution~\cite{stanley2002evolving} to quantum circuits. EXAQC~\cite{kar2026investigating} builds on the asynchronous, island-based search used in EXAMM~\cite{ororbia2019investigating} and searches jointly over circuit structure and parameters. Its parent links, operator records, and population events let us examine how different search configurations arrived at their final circuits.

\paragraph{\textbf{Tools for inspecting evolutionary runs.}}
Our work brings lineage, operator, and population analyses into one interface backed by the same run records. EXAQC stores the records in SQLite~\cite{sqlite} and uses a shared analysis layer for its dashboard and Model Context Protocol (MCP) server~\cite{mcp}. The dashboard lets researchers inspect individual genomes and compare runs. The MCP tools let an agent combine those operations to answer follow-up questions, such as whether broader ancestry is associated with better final fitness across runs. Run and genome identifiers connect the answer back to the records that support it.

%% file: 03-methodology.tex
\section{Methodology}
\label{sec:methodology}

A best-fitness curve shows when a search improved. To see which operators produced those improvements, how ancestry spread across islands, or whether the search objective tracked the reported task metric, we need the evaluated genomes and the events that connect them. EXAQC records this information as the search runs and makes it available for live and retrospective analysis. In Appendix ~\ref{sec:appendix:dashboard}, Figure~\ref{fig:dashboard-run} shows how the EXAQC dashboard tracks population loss across insertions and lets users filter and inspect individual genomes. Figures~\ref{fig:dashboard-lineage} and~\ref{fig:dashboard-circuit} show how users can trace genome~1868's ancestry and inspect its encoder, quantum circuit, and decoder.

\paragraph{Recording the Search} We keep a record of each evaluated genome, including discarded offspring. Parent links support ancestry queries, and operator and outcome records let us compare accepted offspring, improvements over parents, and new global bests. Each run has its own archive, which also records the configuration needed to interpret comparisons across runs. The genome record and archive layout are described in Sections~\ref{sec:architecture:genome} and~\ref{sec:architecture:archive}.
% \label{sec:methodology:record}
%\label{sec:methodology:archive}

\paragraph{Reconstructing Population History} After a genome evaluation returns, we compare population membership before and after the update and record the genome IDs added and removed. The same event format captures steady-state replacement, duplicate eviction, and island extinction. Replaying the events recovers membership at any recorded step, so statistics such as the best, mean, or worst value of a metric can be computed when needed. This replaces an earlier profiler that computed a fixed set of statistics during the run.
%\label{sec:methodology:events}

\paragraph{Inspecting Runs} Researchers can inspect progress and individual genomes in the dashboard during or after a run. Agents can use the same analysis functions to follow up on a finding, for example by tracing the best genome's ancestry and comparing the islands represented across runs. Run and genome IDs let researchers check the evidence behind an answer.

%\label{sec:methodology:observe}
%\label{sec:methodology:mcp}

%% file: 04-architecture.tex
\section{Architecture}
\label{sec:architecture}

\begin{figure}[t]
\centering
\begin{tikzpicture}[
  font=\scriptsize,
  box/.style={draw, rounded corners=2pt, align=center, inner sep=3pt, fill=white},
  store/.style={box, fill=gray!12},
  actor/.style={box, fill=blue!6},
  group/.style={draw=gray!70, dashed, rounded corners=4pt, inner sep=6pt},
  grouplabel/.style={font=\scriptsize\itshape, text=gray!40!black},
  flow/.style={-{Stealth[length=4pt]}, semithick},
  readflow/.style={-{Stealth[length=4pt]}, semithick, densely dashed},
  lbl/.style={font=\tiny, align=center, fill=white, inner sep=1pt},
]
  % search (MPI job)
  \node[box, text width=3.1cm] (master) {\textbf{Master (rank 0)}\\EXAQC search: generates,\\inserts and records genomes};
  \node[box, text width=2.6cm, right=1.7cm of master] (workers) {\textbf{Worker ranks 1..N}\\train and evaluate\\genomes};
  \draw[flow] ([yshift=5pt]master.east) -- node[lbl, above=1pt] {genome} ([yshift=5pt]workers.west);
  \draw[flow] ([yshift=-5pt]workers.west) -- node[lbl, below=1pt] {evaluated genome} ([yshift=-5pt]master.east);

  % run directory
  \node[store, text width=3.1cm, below=1.25cm of master] (archive) {\textbf{\texttt{genomes.sqlar}}\\genome JSON, summary rows,\\parent links, population\\events, run provenance};
  \node[store, text width=2.6cm, right=0.35cm of archive] (sidecar) {\textbf{\texttt{annotations.sqlite}}\\notes and tags};
  \node[store, text width=1.7cm, right=0.35cm of sidecar] (best) {\texttt{best\_*.json}\\\texttt{best\_*.png}\\\texttt{run.log} (opt.)};
  \draw[flow] (master) -- node[lbl, right=2pt] {genome and\\population events} (archive);

  % dashboard process
  \node[box, text width=5.0cm, below=1.35cm of archive.south west, anchor=north west] (viewer) {\textbf{Shared analysis layer}\\run discovery, queries, recomputed statistics};
  \node[box, text width=2.3cm, below=0.75cm of viewer.south west, anchor=north west] (api) {JSON API and\\web application};
  \node[box, text width=2.3cm, below=0.75cm of viewer.south east, anchor=north east] (mcp) {\textbf{MCP tools}\\\texttt{/mcp} or stdio};
  \node[box, text width=2.0cm, right=0.35cm of viewer] (render) {\textbf{Render worker}\\diagrams and plots};
  \draw[readflow] (archive.south) -- node[lbl, right=2pt] {read-only,\\short transactions} (archive.south |- viewer.north);
  \draw[readflow] (sidecar.south) -- ([xshift=-0.45cm]viewer.north east);
  \draw[flow] (viewer.east) -- (render.west);
  \draw[flow] (api.north |- viewer.south) -- (api.north);
  \draw[flow] (mcp.north |- viewer.south) -- (mcp.north);

  % consumers
  \node[actor, right=0.9cm of mcp, text width=1.9cm] (agent) {\textbf{LLM agent}};
  \node[actor, left=0.9cm of api, text width=1.6cm] (user) {\textbf{Researcher}\\(browser)};
  \draw[flow] (agent.west) -- (mcp.east);
  \draw[flow] (user.east) -- (api.west);

  \begin{scope}[on background layer]
    \node[group, fit=(master)(workers)] (job) {};
    \node[group, fit=(archive)(sidecar)(best)] (rundir) {};
    \node[group, fit=(viewer)(render)(api)(mcp)] (dash) {};
  \end{scope}
  \node[grouplabel, anchor=south east] at (job.north east) {search job (MPI)};
  \node[grouplabel, anchor=south east] at (rundir.north east) {run directory (local or shared file system)};
  \node[grouplabel, anchor=north east] at (dash.south east) {dashboard process (one port)};
\end{tikzpicture}
\caption{Overview of the architecture. Solid arrows carry genomes or requests;
dashed arrows are read-only access. One dashboard process can serve multiple run directories through a shared
analysis layer used by the web application and the MCP tools.}
\label{fig:architecture}
\end{figure}
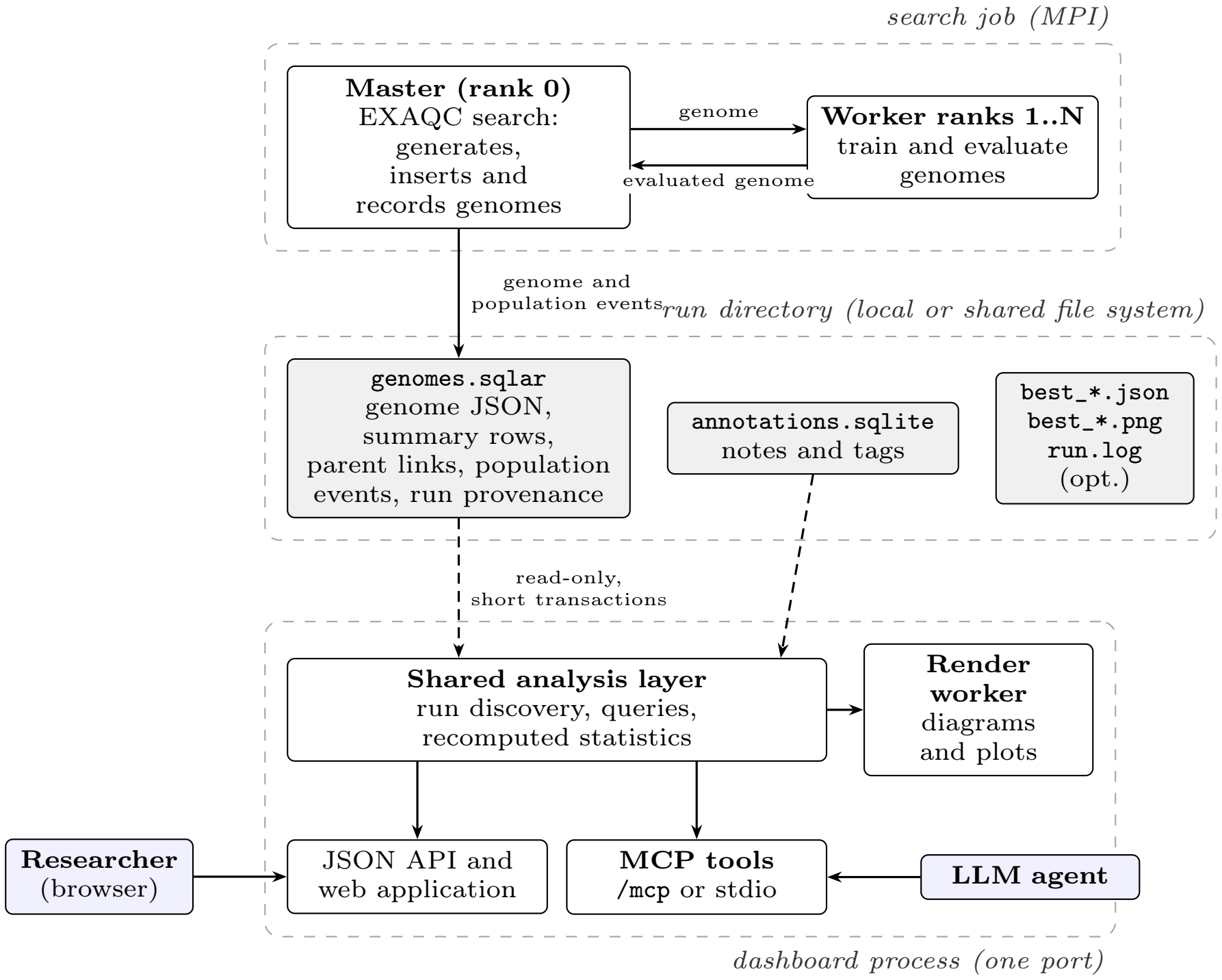

Figure~\ref{fig:architecture} shows the workflow. The MPI master (rank~0) generates genomes, workers train and evaluate them, and the master processes completed evaluations and writes the run archive. The run directory also contains the run log and, in the archive version shown here, current-best files. A separate process discovers these directories and exposes the same analysis code through a browser dashboard and Model Context Protocol (MCP) tools~\cite{mcp}. Notes and tags are stored in a separate database which allows write permissions from the dashboard and MCP tools.

\subsection{Genome Records}
\label{sec:architecture:genome}

The archive uses the same JSON genome representation as the MPI workers. Each record includes the genome number, task and target, simulation backend, and everything needed to reload the trained circuit: qubit registers, gates, parameters, and any classical encoder or decoder with its constructor arguments and trained weights. Gates store their type, qubits, depth, and enabled state. Innovation numbers identify inherited gates across genomes, as in NEAT~\cite{stanley2002evolving}.

Records also include training hyperparameters, ranking loss, task metrics, parent IDs, applied operators, crossover type, and island assignments. Each outcome identifies a global best, local best, ordinary insertion, or discard. Discard records include the reason and competing genome when available. Timestamps, worker identity, and target island state provide context for asynchronous runs. The insertion steps at generation and return show how far the search progressed during evaluation.

Training histories use \texttt{\_epoch\_metrics} and \texttt{\_episode\_metrics} suffixes to identify their indexing. They store task-specific measurements, such as per-class accuracy for classification, fidelity to the teacher circuit for imitation, and returns and update losses for reinforcement learning. Records also retain the best metrics, when they occurred, and the trainable parameter count. Readers can discover new metrics without schema changes and flatten nested values for plotting or aggregation. 

%The supplementary material includes a Walker2d record and a per-task breakdown. Section~\ref{sec:results:serialization} compares JSON with the binary formats tested for storage and transport.

\subsection{The Run Archive}
\label{sec:architecture:archive}

One embedded file, \texttt{genomes.sqlar}, holds the record of each run in SQLite Archive format~\cite{sqlite,sqlar}. Before this work, EXAQC could write about 60,000 files for a 20,000-genome run, which was challenging to manage. Further, consolidating those writes reduces file creation on the high performance shared files ystems such as Lustre and GPFS used for EXAQC runs, and further requires no database service on the cluster. These archives can be copied as a unit after a run, and a standard \texttt{sqlite3} shell can extract genome records. The master process is the sole writer because it already processes population updates in order.

\begin{figure}[t]
\centering
\begin{tikzpicture}[
  font=\scriptsize,
  box/.style={draw, rounded corners=2pt, align=center, inner sep=3pt, fill=white},
  store/.style={box, fill=gray!12},
  flow/.style={-{Stealth[length=4pt]}, semithick},
  lbl/.style={font=\tiny, align=center, fill=white, inner sep=1pt},
]
  \node[box, text width=2.2cm] (genome) {evaluated genome\\and its outcome};
  \node[store, text width=3.4cm, right=1.3cm of genome, yshift=0.95cm] (member) {\texttt{sqlar}: compressed JSON record};
  \node[store, text width=3.4cm, below=0.15cm of member] (summary) {\texttt{genomes}: summary row,\\indexed \texttt{loss}, \texttt{target\_metric}};
  \node[store, text width=3.4cm, below=0.15cm of summary] (parents) {\texttt{genome\_parents}: parent links};
  \node[store, text width=3.4cm, below=0.45cm of parents] (events) {\texttt{population\_events}: added\\and removed genome numbers};
  \draw[flow] (genome.east) -- ++(0.55,0) |- (member.west);
  \draw[flow] (genome.east) -- ++(0.55,0) |- (summary.west);
  \draw[flow] (genome.east) -- ++(0.55,0) |- (parents.west);
  \draw[flow] (genome.south) |- node[lbl, pos=0.75, below=1pt] {if membership changed} (events.west);
  \node[draw=gray!70, dashed, rounded corners=3pt, fit=(member)(summary)(parents), inner sep=3pt, label={[font=\tiny\itshape, text=gray!40!black]above:one transaction}] {};

  \node[box, text width=2.9cm, right=1.0cm of summary] (readers) {\textbf{Readers}: rank, filter\\and trace ancestry on the\\projections; fetch a record\\only when it is opened};
  \draw[flow, densely dashed] (summary.east) -- (readers.west);
  \draw[flow, densely dashed] (member.east) -| (readers.north);
  \draw[flow, densely dashed] (events.east) -| (readers.south);
\end{tikzpicture}
\caption{Writes after an evaluation returns. The genome record, summary, and
parent links share a transaction. Population events are written when
membership changes. Indexed summaries support routine queries, while readers
can request the full genome record for detailed inspection.}
\label{fig:insertion}
\end{figure}
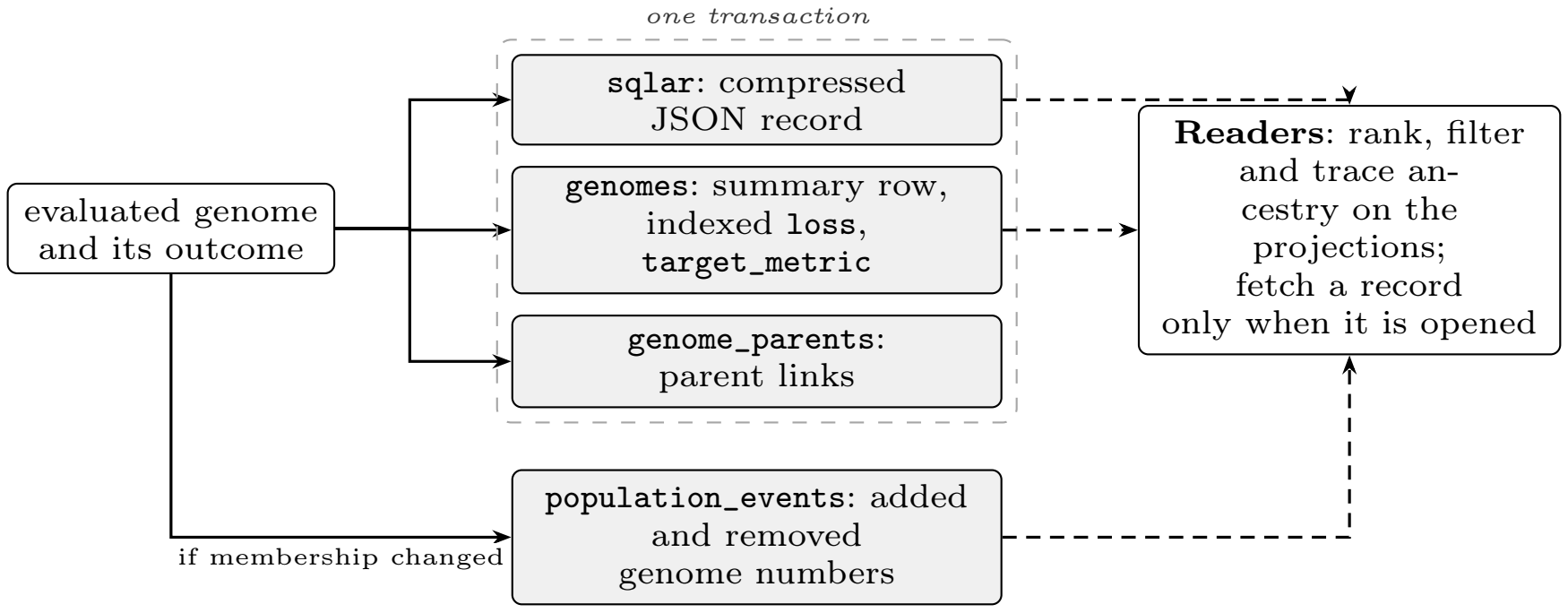

Figure~\ref{fig:insertion} shows what the master process writes when an evaluation returns. It writes the genome JSON, summary row, and parent links in one transaction. It writes a population event when membership changes. Table~\ref{tab:archive} describes the archive. Genome JSONs are the authoritative records. Indexed summary columns and parent links support ranking, filtering, and ancestry queries without decoding every genome. New projections can be derived later from the fields already recorded. Run metadata includes the command line, start time, code version, environment, population strategy, operator weights and rates, and the island topology. This provides the settings needed to interpret a comparison. Appendices~\ref{sec:results:storage} and \ref{sec:results:scaling} report storage and query costs.

\begin{table}[t]
\centering
\caption{Tables in a run's archive (format version~5). The genome JSON in \texttt{sqlar} is the record; every other genome-level table is derived from it on insertion.}
\label{tab:archive}
\setlength{\tabcolsep}{4pt}
\begin{tabularx}{\textwidth}{@{}l>{\raggedright\arraybackslash}X@{}}
\toprule
Table & Contents \\
\midrule
\texttt{sqlar} & Each genome's JSON as member \texttt{all\_genomes/genome\_<n>.json}, zlib-compressed when that is smaller. \\
\texttt{genomes} & One summary row per genome: insertion order and time, insert type, operators, crossover type, island, gate, enabled-gate and parameter counts, decomposed CNOT and rotation counts, the insertion it was generated at, its evaluation time and the host and rank that evaluated it, its discard reason, the final value of every recorded metric, and the fitness; plus \texttt{loss} and \texttt{target\_metric} as indexed generated columns. \\
\texttt{genome\_parents} & One (child, parent) row per parent link, indexed in both directions. \\
\texttt{population\_events} & For each insertion that changed the population, the genome numbers added and removed. \\
\texttt{run\_info} & Format version; command line and start time; git commit, host and library versions; task and population strategy; operator selection weights and rates; island topology. \\
\bottomrule
\end{tabularx}
\end{table}

These archives also support restarting or continuing a stopped run. It records the configuration, population, last insertion, and highest gate innovation number, allowing the search to resume with consistent numbering. The random number generator states are outside this record, so a restart need not reproduce the trajectory of an uninterrupted run. The current-best files in this version are replaced atomically.

\subsection{Reading Live Runs}
\label{sec:architecture:dashboard}

Readers use read-only connections and short transactions. Long scans fetch records in batches of 200 to limit the time a reader holds the database. The archive uses write-ahead logging on local disks and a persistent rollback journal with \texttt{-{}-shared\_file\_system}. The latter works without the shared memory required by write-ahead logging and avoids repeated journal creation. A locked write is retried with increasing delays. If the retries fail, the write is logged and skipped. These choices limit interference from live readers, although lock contention can still occur on shared file systems.

The dashboard discovers archives in supplied directories or by rescanning a watched directory every five seconds. Its live views poll for new evaluations. A researcher can compare run progress, filter genomes by outcome, operator, or island, and inspect ancestry or cross-island offspring. Run views recompute population statistics from the events. Genome views show the circuit, training history, relatives, and commands to refine, evaluate, or visualize the genome. Comparison views align gates by innovation number, summarize progress across runs, and export operator outcomes as \LaTeX{} tables. A separate worker renders and caches circuit diagrams and training plots on demand, as during study of a Walker2d benchmark experiments it was found that saved circuit diagrams accounted for 82\% of the archive (Appendix~\ref{sec:results:storage}).

\subsection{Agent Queries and Annotations}
\label{sec:architecture:mcp}

The MCP server gives agents access to the dashboard's analysis functions. It is available at \texttt{/mcp} over streamable HTTP, or as a standalone process over standard input and output. When hosted with the dashboard on a login node or workstation, the browser and agent can share one forwarded port. Table~\ref{tab:mcp-tools} lists the MCP tools. Where available, results include dashboard links that let the researcher inspect the same records.

\begin{table}[t]
\centering
\caption{The MCP tools. The annotation writers are offered only when the server is started with \texttt{-{}-allow\_annotations}; every other tool reads.}
\label{tab:mcp-tools}
\setlength{\tabcolsep}{4pt}
\begin{tabularx}{\textwidth}{@{}l>{\raggedright\arraybackslash}X@{}}
\toprule
Group & Tools \\
\midrule
Discovery & \texttt{list\_runs}, \texttt{describe\_run}, \texttt{describe\_schema} \\
Genomes & \texttt{list\_genomes}, \texttt{get\_genome}, \texttt{genome\_metrics}, \texttt{compare\_genomes}, \texttt{genome\_lineage} \\
Aggregates & \texttt{fitness\_summary}, \texttt{operator\_insertion\_rates}, \texttt{progress\_series}, \texttt{gate\_statistics}, \texttt{compare\_runs} \\
Queries & \texttt{query\_sql} (capped), \texttt{export\_query} (paged, for bulk collection) \\
Annotations & \texttt{list\_annotations}; \texttt{add\_note}, \texttt{tag\_genome}, \texttt{untag\_genome} \\
\bottomrule
\end{tabularx}
\end{table}

A raw fitness series for the 20,000-genome benchmark run takes about 1.8~MB to serialize. The tools return summaries for common questions and cap or downsample larger responses. Genome listings default to 50 rows and allow up to 200, and progress series return up to 500 points. Large interactive tabular results are capped around 64~KiB, with truncation flagged when rows are removed. Bulk export supports pages of up to 50,000 rows. Errors identify problems such as an unknown run, a missing metric, or a missing SQL column so the agent can revise its request.

For questions beyond the typed tools, \texttt{query\_sql} and \texttt{export\_query} accept a single read-only \texttt{SELECT} or \texttt{WITH} statement. A multi-run query gathers tables from up to 64 runs into one in-memory database and identifies each source with a \texttt{run} column. This avoids the limit on attached databases (Appendix~\ref{sec:results:scaling}). The \texttt{genome\_operators} view contains one row per applied operator, and notes and genome tags are also queryable. SQLite's authorizer restricts operations and a progress handler stops queries that exceed their time budget.

\paragraph{Annotations.}
\label{sec:architecture:annotations}
Notes and tags live in \texttt{annotations.sqlite}. Notes are append-only, and a removed tag retains its removal time. Each entry records its source, timestamp, and optional author. Annotation writes are disabled by default and can be enabled with \texttt{-{}-allow\_annotations}. Reading annotations does not create the database, and the dashboard checks the origin of write requests.

\subsection{Applying the Design to Other Evolutionary Systems}
\label{sec:architecture:takeaways}

The same design can support other representations and population strategies. A framework needs to serialize individuals, preserve their parent and operator links, and record population changes in order. It can then compute analyses from those records and reuse them for human and agent interfaces. Table~\ref{tab:takeaways} summarizes the design.

\begin{table}[!htb]
\centering
\caption{Design principles, how EXAQC realizes them, and how another evolutionary system can adopt them.}
\label{tab:takeaways}
\setlength{\tabcolsep}{3pt}
\renewcommand{\arraystretch}{1.08}
\resizebox{0.8\linewidth}{!}{
\begin{tabularx}{\textwidth}{@{}>{\raggedright\arraybackslash}p{2.35cm}>{\raggedright\arraybackslash}X>{\raggedright\arraybackslash}X@{}}
\toprule
Principle & In EXAQC & To adopt elsewhere \\
\midrule
Self-describing individuals & Genome JSON with structure, weights, configuration, fitness, learning curves, lineage and fate & Serialize every evaluated individual, including discarded ones, with its parents, operators, outcome and why, and when and where it was evaluated \\
Population events & Population deltas per insertion & Log which individuals entered and left the population; compute statistics when asked \\
One embedded archive per run & \texttt{genomes.sqlar}, one writer & Use an embedded database written by the master; avoid per-individual files on shared file systems \\
Records separate from projections & JSON members plus indexed summary columns & Keep the full record canonical; extract only what is sorted and filtered on \\
Provenance at start & \texttt{run\_info} & Store command line, code version, environment and operator configuration with the results \\
Live reads & Read-only short transactions, on-demand rendering, annotation sidecar & Keep readers read-only and store annotations separately and render derived artifacts on demand \\
Shared analysis layer & Dashboard and MCP over shared code, with deep links & Implement analyses once; expose them to people and to agents from the same code \\
Bounded tool results & Typed aggregates, capped listings, guarded SQL, paged export & Prefer aggregates, cap and page results, and make arbitrary queries read-only by construction \\
\bottomrule
\end{tabularx}
}
\end{table}

%% file: 05-datasets.tex
\section{Datasets and Run Archives}
\label{sec:datasets}

\paragraph{Classification runs.}
The evolutionary analyses use EXAQC runs on four UCI classification benchmarks: Breast Cancer, Iris, Seeds, and Wine. The archive collection contains 234 runs and 237,276 evaluated genomes. Of these runs, 196 use six islands of 20 genomes, and 38 use a single steady-state population of 30 genomes. The island runs use one of five connection topologies: a $2 \times 3$ mesh, a ring, a fully connected graph, a star, or a random graph with one to five links per island. Each dataset and configuration was run with 8--10 random seeds and a nominal budget of 1,000 genome evaluations per run. We use all 234 runs to examine variation operators and circuit composition. The lineage and island-mixing analyses use the 196 island runs. Each archive records the fitness, parents, applied operators, and selection outcome of evaluated genomes, including discarded offspring. These records let us trace the ancestry of the best genome and compare operator outcomes across the evaluated offspring.

\paragraph{System benchmarks.}
The storage benchmarks use EXAQC archives from Wine classification and Walker2d reinforcement learning. Both tasks are represented at 20,000 genomes. The serialization comparison uses a sample of 50 Walker2d genomes. We measure MCP tool latency and response size on a 20,000-genome archive and test query scaling from 1,000 to 20,000 genomes.

%% file: 06-results.tex
\section{Results}
\label{sec:results}

Two UCI case studies show how an agent can investigate topology and operator outcomes. A Walker2d case shows how the same interface can be used to inspect reinforcement-learning runs and reports the cost of storing a larger run. The workflows illustrate tool use. The numerical findings come from the archived-run analyses and benchmarks. Additional UCI results appear in Appendix~\ref{sec:appendix:uci-results}.

\subsection{Use Case 1: Does Topology Change Who Contributes to the Best Circuit?}

\begin{table}[!htb]
\centering
\caption{Island mixing by topology, pooled over datasets. Lineage statistics describe the ancestry of the final best genome and the number of distinct islands represented in that lineage.}
\label{tab:uci-mixing}
\footnotesize
\setlength{\tabcolsep}{4pt}
\resizebox{\columnwidth}{!}{%
\begin{tabular}{lccccc}
\toprule
Topology & Runs & Lineage islands & Ancestors & Islands w/ new best & Top share \\
\midrule
Fully connected & 40 & 5.4 $\pm$ 1.2 & 63 $\pm$ 36 & 5.4 $\pm$ 0.6 & 0.34 $\pm$ 0.09 \\
Mesh $2\times3$ & 39 & 4.7 $\pm$ 1.6 & 69 $\pm$ 46 & 5.7 $\pm$ 0.5 & 0.33 $\pm$ 0.09 \\
Random (1--5) & 38 & 4.6 $\pm$ 1.6 & 49 $\pm$ 38 & 5.6 $\pm$ 0.5 & 0.34 $\pm$ 0.09 \\
Ring & 40 & 4.2 $\pm$ 1.4 & 54 $\pm$ 37 & 5.5 $\pm$ 0.6 & 0.35 $\pm$ 0.09 \\
Star & 39 & 4.2 $\pm$ 1.6 & 49 $\pm$ 36 & 5.2 $\pm$ 0.8 & 0.38 $\pm$ 0.10 \\
\bottomrule
\end{tabular}%
}
\end{table}

\begin{figure}[!htb]
    \centering
    \includegraphics{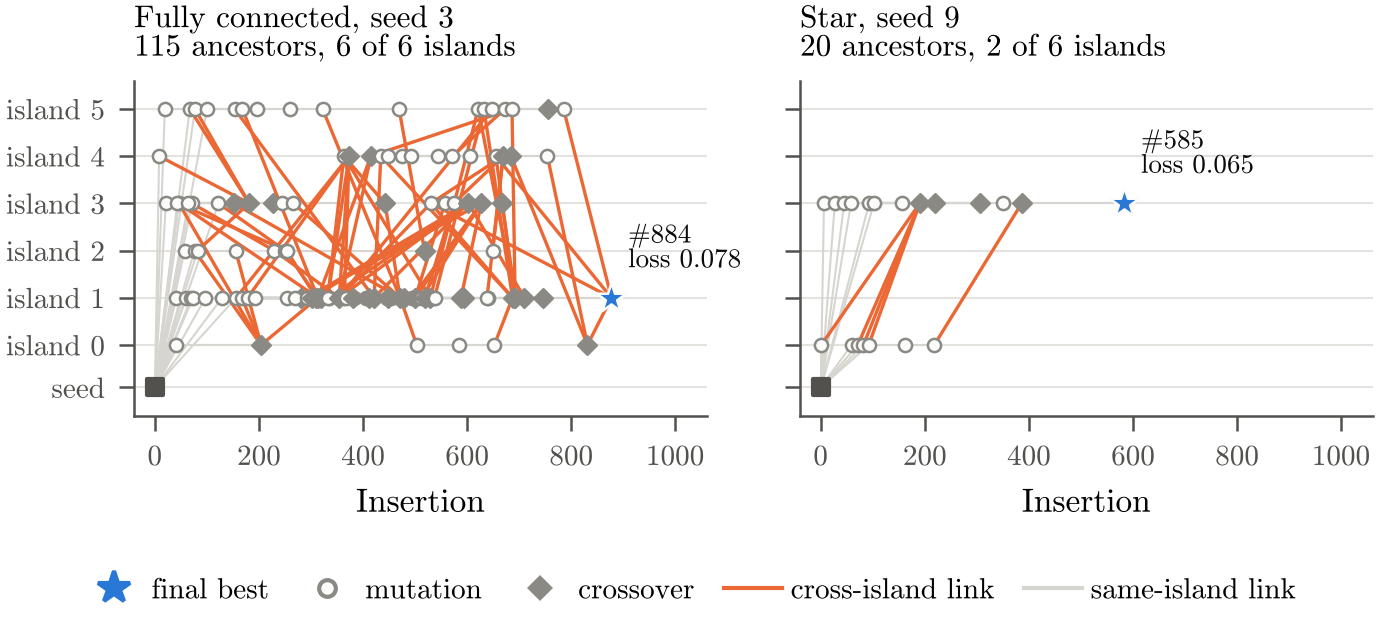}
    \caption{Complete ancestry of the best genome in two Wine runs, placed by insertion step and island. Orange links join a child to a parent on a different island; all lineages start from the shared seed genome.}
    \label{fig:lineage}
\end{figure}

% As an example, Figure~\ref{fig:lineage} traces the best genomes from two Wine runs back to their shared seed genome. In the fully connected run, genome \#884 had 115 ancestors across all six islands. In the star run, genome \#585 had 20 ancestors across two islands and reached a lower loss (0.065 versus 0.078). This pair illustrates how the best genomes can emerge from very different search histories.

\paragraph{Compare final fitness.}
The agent uses \texttt{list\_runs} and \texttt{describe\_run} to identify island runs and verify their datasets and topologies. It then uses \texttt{compare\_runs} to retrieve each run's lowest loss for comparison within each dataset. The reference analysis found no significant differences among the five topologies on any of the four datasets (Kruskal--Wallis, $p=0.34$--$0.96$, Table~\ref{tab:uci-loss}). This leaves open whether the topologies differed in how they reached their best circuits.

\paragraph{Trace the best genomes.}
For each run, the agent can identify the lowest-loss genome with \texttt{list\_genomes} and trace its parents with \texttt{genome\_lineage}. If the query reaches its depth limit, the agent can continue from the ancestors at that boundary. If the response is truncated, it can retrieve parent links in bounded batches through guarded SQL. The agent counts distinct islands after removing duplicate ancestor IDs within each run. The run and best-genome IDs make each count traceable to its source.

Across the 196 island runs, the best genome's ancestry spanned an average of $5.4 \pm 1.2$ islands in fully connected networks and $4.2 \pm 1.4$ in both ring and star networks (Table~\ref{tab:uci-mixing}). The breadth of the family history showed little association with the final-loss rank within the dataset (Spearman $\rho=-0.04$, $p=0.57$).

As an example, Figure~\ref{fig:lineage} traces the best genomes from two Wine runs back to their shared seed genome. The fully connected run's best genome (\#884) had 115 ancestors across all six islands and a loss of 0.078. The star run's best genome (\#585) had 20 ancestors across two islands and reached a lower loss of 0.065.

\subsection{Use Case 2: Does the Most Productive Operator Usually Beat Its Parents?}

\paragraph{Compare offspring outcomes.}
The first step is to retrieve counts of accepted, discarded, and new-best offspring using \texttt{operator\_insertion\_rates}. Dividing new-global-best counts by the number of evaluated offspring for each operator accounts for differences in how often operators are used. The analysis credits an offspring once to each operator recorded for it, so offspring with multiple operators contribute to more than one group.

\paragraph{Check performance against parents.}
The agent can then use guarded SQL to join operator records and parent links to the corresponding fitness values. For each offspring with recorded parent fitness, it can check whether the offspring's loss was lower than the lowest parent loss, then summarize the rate per run. This measures a different outcome from setting a new best for the whole run. The run selection, metric definitions, and query provide the information needed to check the comparison.

Across all 234 UCI runs, $n$-ary crossover produced the most new global bests per 100 offspring ($2.83 \pm 1.87$). It beat its best parent in $20.6 \pm 7.4\%$ of cases, compared with $25.2 \pm 7.9\%$ for binary crossover (Table~\ref{tab:uci-ops}). The answer to which crossover performed best therefore depends on the outcome being measured. These rates describe offspring produced under the recorded search settings.

\begin{table}[t]
\centering
\caption{Operator statistics. Type: M = mutation (selection weight), X = crossover (initial rate). Share denotes the percentage of offspring produced by an operator; offspring may be attributed to multiple operators. Accepted denotes the percentage inserted into the population; New bests denotes global-best improvements per 100 offspring; Beat parent denotes offspring with lower loss than their best parent.}
\label{tab:uci-ops}
\footnotesize
\setlength{\tabcolsep}{2.5pt}
\resizebox{\columnwidth}{!}{%
\begin{tabular}{llcccc}
\toprule
Operator & Type & Share (\%) & Accepted (\%) & New bests/100 & Beat parent (\%) \\
\midrule
Add gate & M (11) & 55.7 $\pm$ 3.4 & 74.3 $\pm$ 13.1 & 1.97 $\pm$ 0.70 & 44.1 $\pm$ 8.8 \\
Clone & M (2) & 13.2 $\pm$ 1.5 & 75.5 $\pm$ 12.0 & 2.05 $\pm$ 1.18 & 51.8 $\pm$ 11.3 \\
Reorder gate & M (2) & 11.3 $\pm$ 1.3 & 75.5 $\pm$ 13.2 & 1.69 $\pm$ 1.31 & 47.8 $\pm$ 10.5 \\
Qubit swap & M (2) & 11.2 $\pm$ 1.3 & 69.9 $\pm$ 13.7 & 1.43 $\pm$ 1.14 & 41.1 $\pm$ 9.2 \\
Disable gate & M (2) & 11.1 $\pm$ 1.4 & 64.7 $\pm$ 12.4 & 1.18 $\pm$ 1.12 & 40.0 $\pm$ 8.4 \\
Mutate some weights & M (2) & 9.1 $\pm$ 1.5 & 71.5 $\pm$ 13.9 & 1.25 $\pm$ 1.22 & 49.0 $\pm$ 11.8 \\
Mutate all weights & M (2) & 9.2 $\pm$ 1.5 & 68.6 $\pm$ 16.0 & 1.25 $\pm$ 1.18 & 45.8 $\pm$ 12.3 \\
Enable gate & M (1) & 3.9 $\pm$ 0.9 & 68.3 $\pm$ 15.7 & 1.35 $\pm$ 1.84 & 43.0 $\pm$ 12.6 \\
\midrule
$n$-ary crossover & X (0.1) & 8.8 $\pm$ 1.3 & 59.8 $\pm$ 13.8 & 2.83 $\pm$ 1.87 & 20.6 $\pm$ 7.4 \\
Binary crossover & X (0.1) & 8.8 $\pm$ 1.2 & 54.8 $\pm$ 12.9 & 1.34 $\pm$ 1.40 & 25.2 $\pm$ 7.9 \\
Exp.\ crossover & X (0.1) & 8.7 $\pm$ 1.1 & 50.3 $\pm$ 11.9 & 1.14 $\pm$ 1.31 & 20.9 $\pm$ 6.7 \\
\bottomrule
\end{tabular}%
}
\end{table}

\subsection{Use Case 3: Tracing Policy Improvement in Walker2d}
\label{sec:results:walker2d}

\begin{figure}[!htb]
  \centering
  \includegraphics{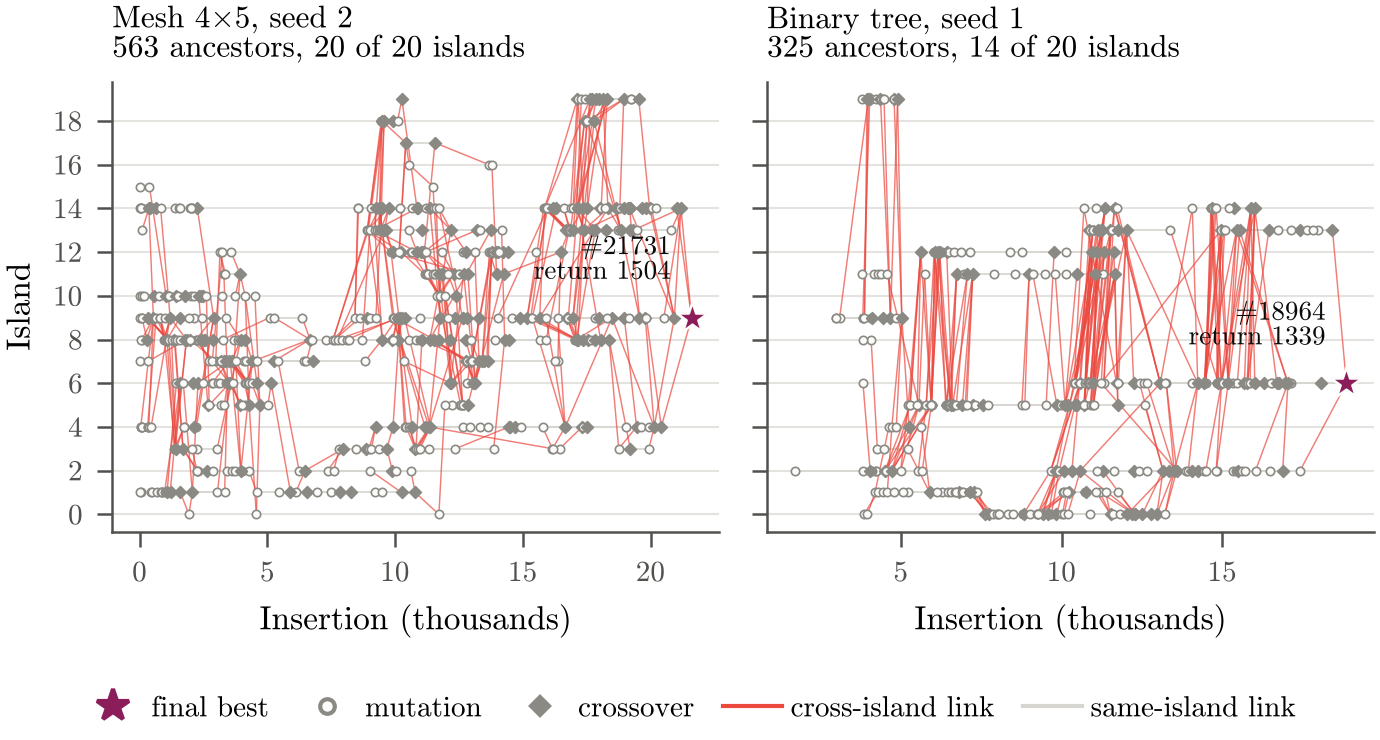}
  \caption{Ancestry of the highest-return genome from the mesh and binary-tree runs. Nodes are placed by insertion and island, and red edges connect a child to a parent from a different island. Stars mark the winning genomes, with returns of 1{,}504 and 1{,}339, respectively.}
  \label{fig:w-lineage}
\end{figure}

% The second prompt asked which islands contributed to each run's best policy. As an example, Figure~\ref{fig:w-lineage} shows that cross-island links recur throughout the mesh run's winning lineage. That lineage has 563 ancestors across all 20 islands. The winning binary-tree lineage also includes cross-island links, with 325 ancestors across 14 islands. The stars mark the final best genomes, whose evaluation returns were 1{,}504 and 1{,}339, respectively.

% The examples reflect a pattern across all 30 runs. The winning lineage drew from 19.8--20.0 islands on average in the fully connected, mesh, and random topologies, compared with 11.6--15.4 in the ring, star, and binary tree (Kruskal--Wallis $p<0.001$). Mean lineage sizes by topology were 714--970 and 248--297 ancestors, respectively. Lineage breadth had little association with final return (Spearman $\rho=0.01$, $p=0.97$). Appendix~\ref{sec:appendix:walker2d} gives the breakdown by topology and the training, operator, and archive results.

We used the agent to examine 30 Walker2d runs across six island topologies, with five seeds per topology. Each run used 20 islands of five genomes, and offspring were trained with PPO. The first prompt in Figure~\ref{fig:w-log1} asked whether any topology finished ahead. Since the runs ended at different points, we also compared the best evaluation returns at a common budget of 17{,}356 insertions. The Kruskal--Wallis tests found no evidence of differences at the matched budget ($p=0.74$) or at the end of the runs ($p=0.48$).

\input{06b--prompts}

The second prompt (Figure~\ref{fig:w-log2}) asked which islands contributed to the best policies. When \texttt{genome\_lineage} returned a missing-column error, the agent followed the archived parent links using SQL. As an example, Figure~\ref{fig:w-lineage} shows that cross-island links recur throughout the winning mesh lineage, which had 563 ancestors across all 20 islands. The winning binary-tree lineage had 325 ancestors across 14 islands. The stars mark the final best genomes, with evaluation returns of 1{,}504 and 1{,}339, respectively.

Across all 30 runs, the best genomes drew ancestry from an average of 19.8--20.0 islands in the fully connected, mesh, and random topologies, compared with 11.6--15.4 in the ring, star, and binary tree (Kruskal--Wallis $p<0.001$). Mean lineage sizes ranged from 714 to 970 ancestors in the first group and from 248 to 297 in the second. The number of islands represented in a lineage showed little association with final return (Spearman $\rho=0.01$, $p=0.97$). For an individual policy, \texttt{progress\_series} can locate a change in best return across genomes, and \texttt{genome\_metrics} can show how the selected policy's return changed during training.

A separate 20{,}000-genome replay measured the cost of keeping these records available. Rendering circuit diagrams on demand reduced the SQLite archive from 2.1~GB to 372~MB and reduced write time from 2.60 to 0.90~ms per genome. Reading and parsing the full run took 5.5~s from SQLite and 4.9~s from loose files. In a separate sample of 50 genomes, MessagePack and pickle both encoded a genome in under 0.03~ms. Appendix~\ref{sec:appendix:walker2d} gives the breakdown by topology and covers the training, operator, and archive results.

\subsection{Cost of Accessing Run Evidence}
\label{sec:results:overview-cost}

On a 20{,}000-genome archive, median tool-call times were under 33~ms (Table~\ref{tab:mcp-cost}). An estimated 148 tokens were needed for an ungrouped \texttt{fitness\_summary}, compared with 4{,}991 tokens for a 50-row genome listing. This makes a short summary a practical starting point before requesting particular genomes or their ancestry. These measurements cover tool execution and result size. The case studies illustrate how the tools can be combined, while answer correctness and end-to-end agent cost require a separate evaluation. The indexed top-10 query took 5--6~$\mu$s at every tested archive size (1{,}000 to 20{,}000 genomes). Grouping 64 runs of 1{,}000 genomes took about 130~ms. Detailed storage, serialization, and scaling measurements are in Appendix~\ref{sec:appendix:system-results}.

\begin{table}[t]
\centering
\caption{Median latency and result size of each MCP tool on a 20,000-genome
archive, over five calls. Token counts estimate size at four bytes per token.}
\label{tab:mcp-cost}
\setlength{\tabcolsep}{5pt}
\resizebox{0.7\linewidth}{!}{
\begin{tabular}{lrrr}
\toprule
Tool & Median (ms) & Size (KiB) & Tokens \\
\midrule
\texttt{list\_runs}                 &  11.7 &  2.0 &    504 \\
\texttt{describe\_run}              &  30.1 &  0.9 &    241 \\
\texttt{list\_genomes} (50 rows)    &   6.5 & 19.5 &  4,991 \\
\texttt{list\_genomes} (200 rows)   &   7.8 & 45.5 & 11,657 \\
\texttt{get\_genome}                &   0.1 &  1.9 &    487 \\
\texttt{compare\_genomes}           &   0.2 &  8.2 &  2,099 \\
\texttt{genome\_lineage}            &   0.5 & 15.2 &  3,903 \\
\texttt{fitness\_summary}           &  27.3 &  0.6 &    148 \\
\texttt{fitness\_summary} (grouped) &  31.0 &  2.9 &    754 \\
\texttt{operator\_insertion\_rates} &   6.6 &  2.1 &    540 \\
\texttt{progress\_series}           &   0.2 &  0.5 &    135 \\
\texttt{gate\_statistics}           &  32.7 &  0.6 &    159 \\
\texttt{compare\_runs}              &   5.9 &  0.7 &    175 \\
\texttt{describe\_schema}           & $<$0.1 &  1.2 &    311 \\
\texttt{query\_sql} (aggregate)     &   2.1 &  0.3 &     67 \\
\texttt{query\_sql} (top-$k$)       &   4.1 &  1.4 &    346 \\
\bottomrule
\end{tabular}
}
\end{table}

%% file: 06b--prompts.tex
\definecolor{wuser}{HTML}{8B1D5B}
\definecolor{wtool}{HTML}{52514E}
\definecolor{wans}{HTML}{EB483E}
\newtcolorbox{wstep}[2][]{enhanced, breakable=false, boxrule=0pt, leftrule=1.6pt,
  colframe=#2, colback=white, sharp corners, left=4pt, right=2pt, top=1pt, bottom=1pt,
  before skip=2pt, after skip=2pt, fontupper=\scriptsize, #1}
\providecommand{\tool}[1]{\texttt{\textbf{#1}}}
\providecommand{\ids}[1]{\texttt{#1}}

% ======================================================================== exploration log, part 1
\begin{figure}[!ht]
\begin{wstep}{wuser}\textbf{Q1.} How did the six island topologies progress on Walker2d, and does any of them finish ahead?\end{wstep}
\begin{wstep}{wtool}
\tool{describe\_run} (MCP) $\rightarrow$ PPO on \texttt{Walker2d-v5}, 20 islands of 5 genomes with island extinction, 6 qubits, fitness = mean return over 30 greedy evaluation episodes.\\
\tool{compare\_runs}\texttt{(30 runs, key="target\_metric")} (MCP) $\rightarrow$ best return per run: median 1{,}071, range 392--1{,}504; overall best \ids{2d\_mesh\_4x5\_2 \#21731} (1{,}504).\\
\textit{All runs:} runs stopped after 17{,}356--31{,}305 insertions and 93--229 wall-clock hours, so topologies are compared at a matched budget of 17{,}356 insertions.
\end{wstep}
\begin{wstep}{wans}\textbf{A1.} No topology finishes ahead: best return does not differ at the matched budget (Kruskal--Wallis $p=0.74$) or at the end of the runs ($p=0.48$). Progress comes in a few large jumps early in each run, followed by long flat stretches (Fig.~\ref{fig:w-progress}).\end{wstep}

\caption{Exploration log for the Walker2d topology runs. The question (plum) is followed by the tool calls and their results (grey) and the conclusion (red).}
\label{fig:w-log1}
\end{figure}

% ======================================================================== exploration log, part 2
\begin{figure}[!ht]
\begin{wstep}{wuser}\textbf{Q2.} Does the topology change who contributes to the best policy?\end{wstep}
\begin{wstep}{wtool}
\tool{genome\_lineage}\texttt{(run="..2d\_mesh\_4x5\_2", genome\_number=21731, depth=1)} (MCP) $\rightarrow$ error: \texttt{no such column: final\_metrics} (format-7 archive).\\
\textit{Agent:} fall back to guarded SQL over \texttt{genome\_parents}.\\
\tool{query\_sql}\texttt{(runs=[mesh\_2, tree\_2\_1], WITH RECURSIVE anc ... COUNT(DISTINCT island))} (MCP) $\rightarrow$\\[1pt]
\hspace*{1em}\begin{tabular}{@{}lrrr@{}}
\ids{2d\_mesh\_4x5\_2 \#21731} & return 1{,}504 & 563 ancestors & 20 of 20 islands\\
\ids{tree\_2\_1 \#18964} & return 1{,}339 & 325 ancestors & 14 of 20 islands
\end{tabular}\\[1pt]
\textit{All runs:} fully connected, mesh and random: 19.8--20 islands, 714--970 ancestors; ring, star and binary tree: 11.6--15.4 islands, 248--297 ancestors.
\end{wstep}
\begin{wstep}{wans}\textbf{A2.} Yes. Dense topologies draw the best policy's ancestry from all 20 islands; sparse ones from 12--15 (Kruskal--Wallis $p<0.001$). As with UCI, wider ancestry is unrelated to the final return (Spearman $\rho=0.01$) (Figs.~\ref{fig:w-lineage-topology}--\ref{fig:w-genomes}).\end{wstep}

% \vspace{4pt}
% \begin{wstep}{wuser}\textbf{Q5.} Which operators produce improvements on Walker2d?\end{wstep}
% \begin{wstep}{wtool}
% \tool{operator\_insertion\_rates}\texttt{(run="..2d\_mesh\_4x5\_2")} (MCP) $\rightarrow$ $n$-ary crossover: 15 global bests from 4{,}588 offspring; add gate: 20 from 15{,}267; mutate all weights: 0 from 2{,}676.\\
% \textit{All runs:} 79\% of offspring are discarded. New global bests per 100 offspring: $n$-ary crossover $0.46\pm0.17$, exponential crossover $0.32\pm0.21$, mutate all weights $0.09\pm0.06$. Offspring that beat their best parent: 4--10\% for every operator.
% \end{wstep}
% \begin{wstep}{wans}\textbf{A5.} $n$-ary crossover produces the most new global bests, as on UCI, but beating a parent is rare for every operator on Walker2d (4--10\%, compared with 20--52\% on UCI). Mutating all weights is the least productive operator on both outcomes (Fig.~\ref{fig:w-operators}).\end{wstep}
\caption{The lineage tool fails on this archive format, so the agent completes the lineage question with guarded SQL.}
\label{fig:w-log2}
\end{figure}

%% file: 07-conclusion.tex
\section{Conclusion}
\label{sec:conclusion}

We extended EXAQC with a queryable archive of evolutionary runs and made the same analyses available through a dashboard and MCP tools. The UCI case studies show what these records add to final-fitness comparisons. The best genomes in fully connected island networks drew ancestry from more islands than those in ring or star networks, even though the final-loss comparisons found no significant differences among the topologies. Similarly, $n$-ary crossover produced the most new global bests per 100 offspring, while binary crossover more often produced offspring that beat their best parent. Each finding depends on a different part of the search record. The tool benchmarks show that agents can retrieve summaries and inspect specific genomes without loading an entire archive into their context. The case studies illustrate how by utilizing a logically structured and robust system for storing experimental results can enable faster and deeper understanding of evolutionary processes by allowing agentic access.  Further, we provide advice for applying our methodology to any evolutionary algorithm, which can help improve time to discovery across the field. This work also lays the groundwork for setting up an autonomous laboratory style system for evolving parameterized quantum circuits.  By additionally adding interfaces for agents to interact with EXAQC itself and submit jobs driven by requested experiments, we can utilize agentic systems for faster improvement and potential discovery of new methods to improve neuroevolution and quantum circuit search algorithms.

%can be combined to investigate a question and trace the answer back to the underlying records. A next step is to compare agent answers with independently computed reference results and measure how consistently the agents return correct answers with evidence that researchers can verify.

%% file: 08-appendix.tex
\section{Additional UCI Results}
\label{sec:appendix:uci-results}

\subsection{Dashboard Visualization}
\label{sec:appendix:dashboard}

\begin{figure}[!htb]
  \centering
  \includegraphics[width=\linewidth]{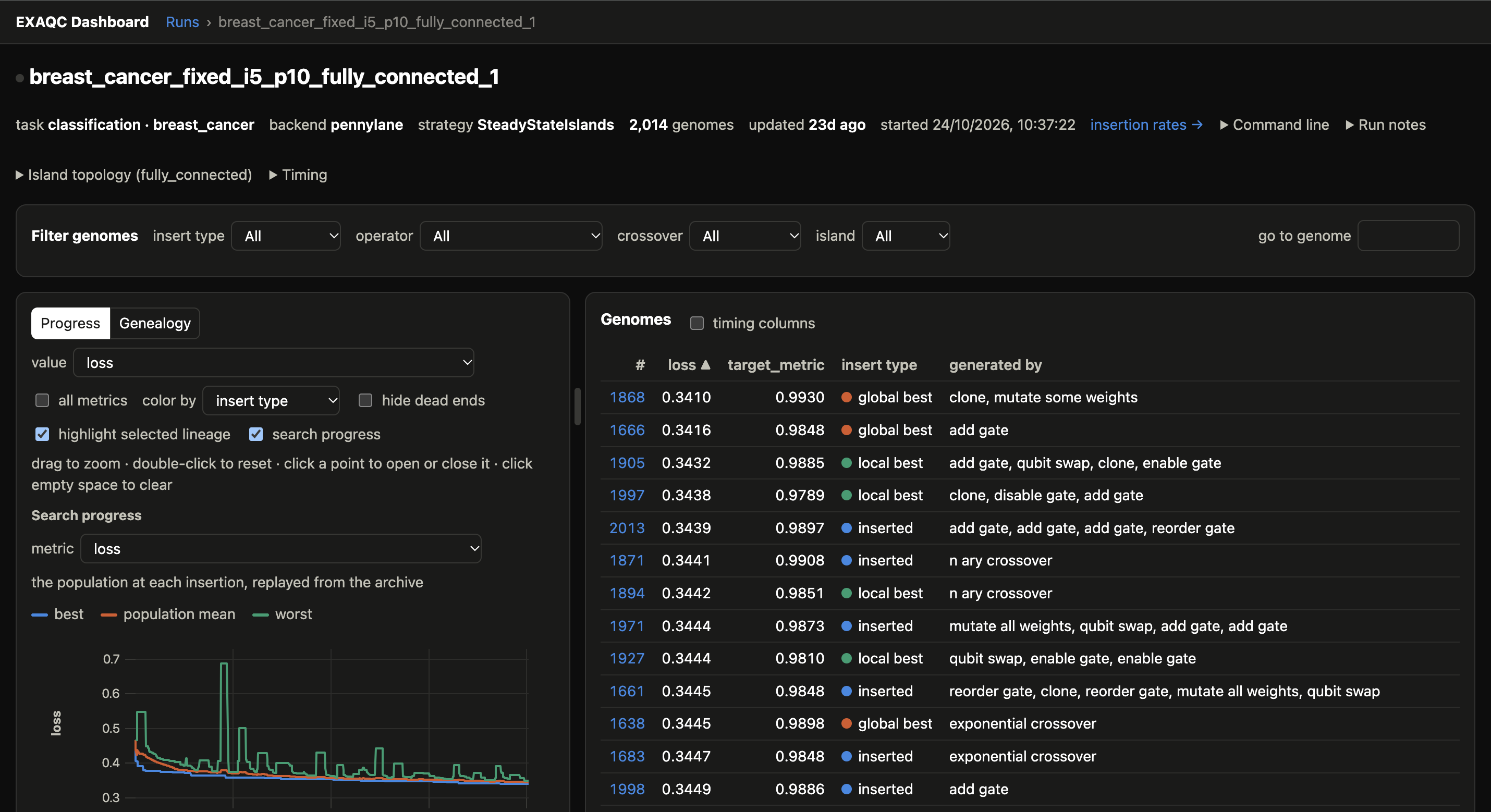}
  \caption{Run overview with the population loss plot and the genome table sorted by loss.}
  \label{fig:dashboard-run}
\end{figure}

The EXAQC dashboard lets users inspect an archived search from the run level down to an individual circuit. Figure~\ref{fig:dashboard-run} shows a fully connected Breast Cancer run with 2,014 genomes. The progress plot shows the best, mean, and worst loss in the population after each insertion. The genome table lists each candidate's loss, task metric, insertion outcome, and generating operators. Users can filter the table by insertion type, operator, crossover, or island.

\begin{figure}[!htb]
  \centering
  \includegraphics[width=\linewidth]{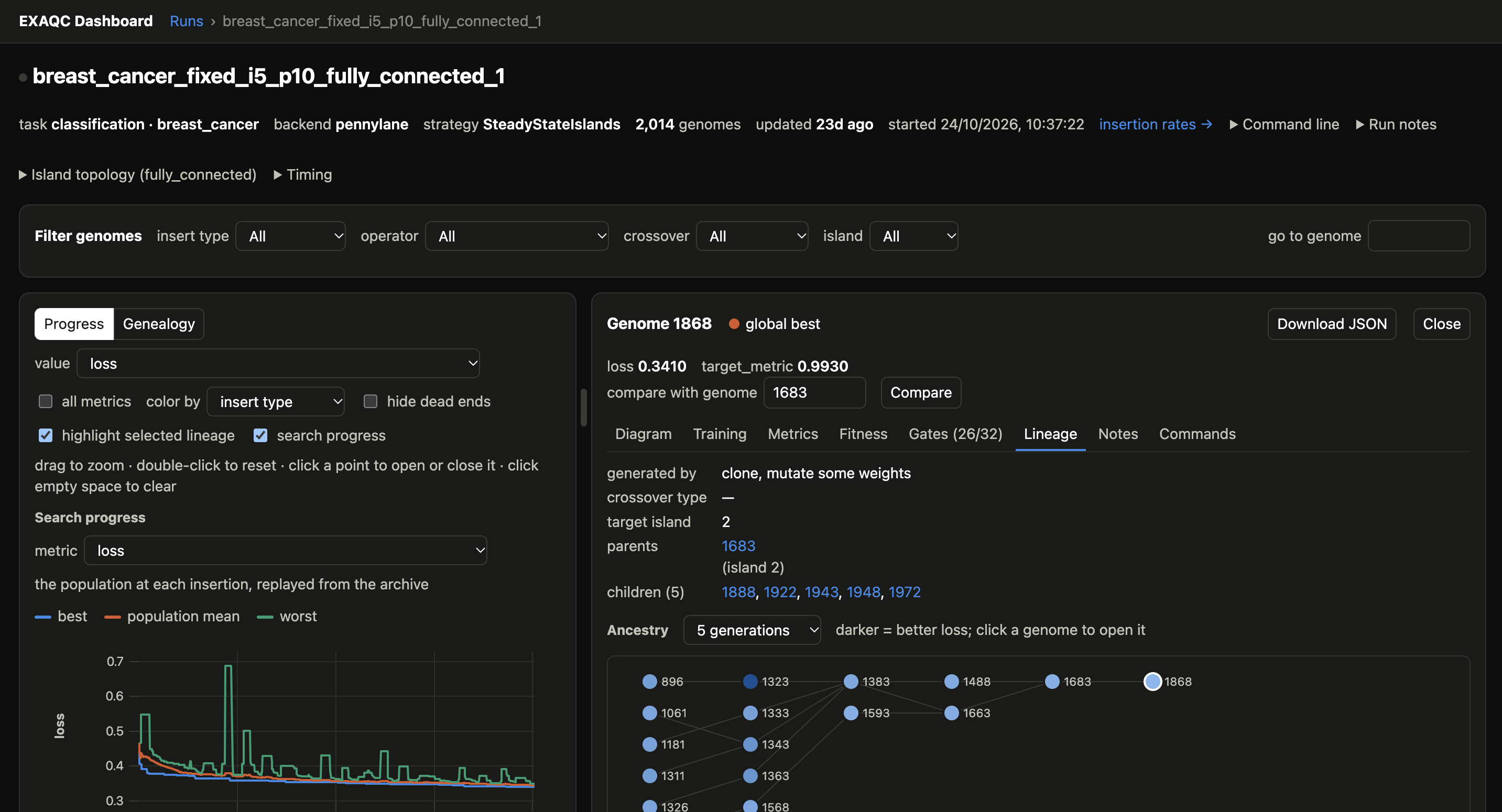}
  \caption{Lineage view for genome~1868, showing its parent, children, and ancestry graph.}
  \label{fig:dashboard-lineage}
\end{figure}

\begin{figure}[!htb]
  \centering
  \includegraphics[width=\linewidth]{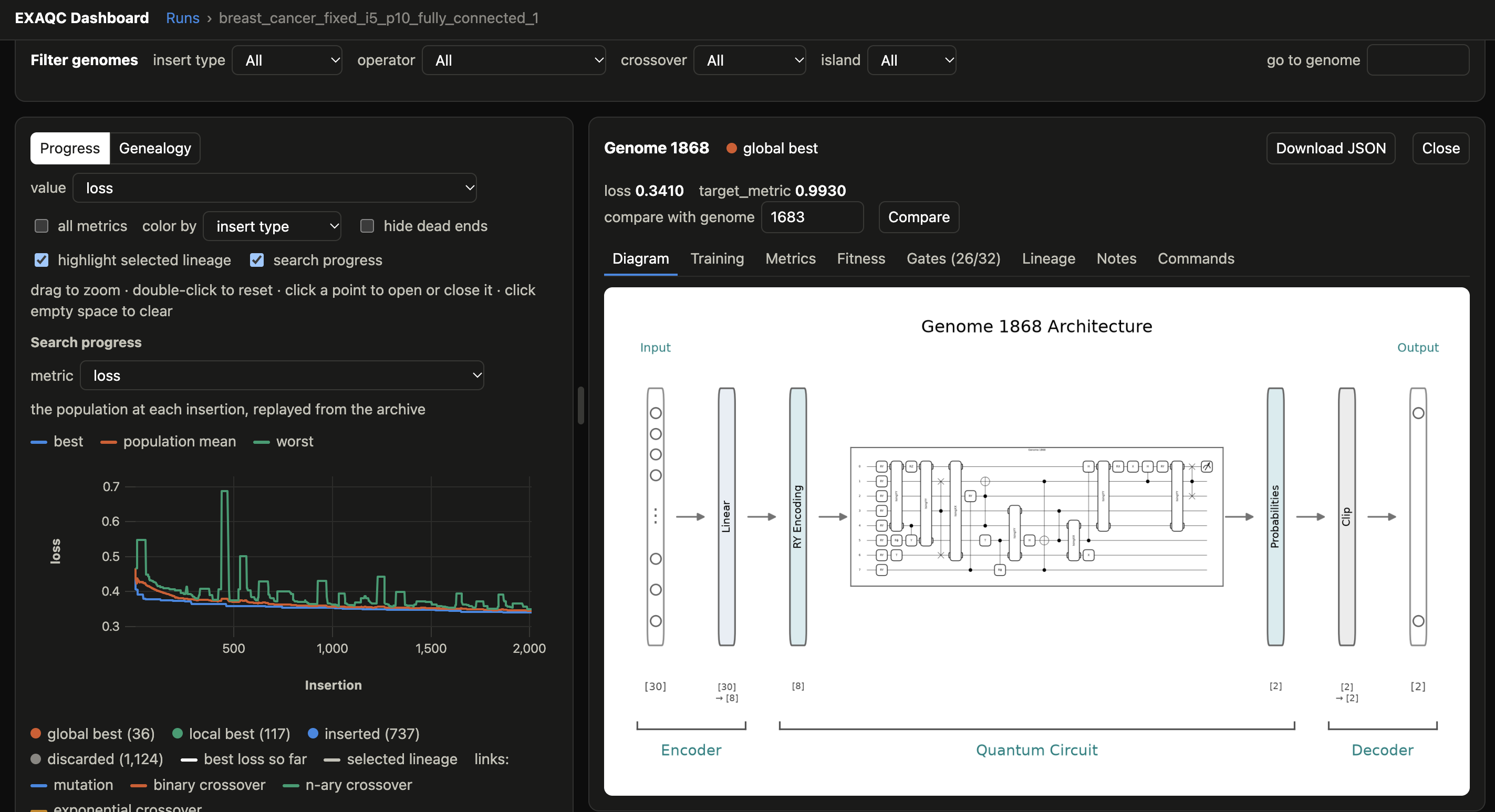}
  \caption{Circuit view for genome~1868, showing the encoder, quantum circuit, probability readout, and decoder.}
  \label{fig:dashboard-circuit}
\end{figure}

Selecting a genome opens its record alongside the progress plot. For genome~1868, the lineage view shows that it was created by cloning genome~1683 and mutating some of its weights (Figure~\ref{fig:dashboard-lineage}). The view also lists its five children and lets users follow its ancestry across generations. The circuit view shows how the same genome produces a prediction (Figure~\ref{fig:dashboard-circuit}).

\subsection{Case Study: Island Topologies on UCI Benchmarks}
\label{sec:uci-topology}

We further investigate whether migration topology influences the quality of evolved quantum circuits in EXAQC's island-based evolutionary search. Experiments use four UCI classification benchmarks: Breast Cancer, Iris, Seeds, and Wine. The island model comprises six islands of 20 genomes, connected using five topologies: a $2\times3$ mesh, ring, fully connected graph, star, and random graph with 1--5 links per island. A single steady-state population of 30 genomes serves as a baseline. Each configuration evaluates 1{,}000 genomes under the same search and hyperparameter-optimization settings and is repeated across 8--10 random seeds, yielding 234 runs in total. For each run, we record the best fitness loss and best fitness accuracy. Results are reported as mean $\pm$ standard deviation across seeds (Tables~\ref{tab:uci-loss} and~\ref{tab:uci-acc}). Differences among the five island topologies are assessed using Kruskal--Wallis tests. Island configurations are compared with the single-population baseline using seed-paired Friedman tests, followed by Holm-corrected Mann--Whitney $U$ tests for pairwise comparisons.

\begin{table}[!ht]
\centering
\caption{Best fitness loss per run on UCI benchmarks (mean $\pm$ standard deviation; lower is better). Bold indicates the best-performing setting for each dataset. The bottom rows report Kruskal--Wallis $p$-values across island topologies and Friedman $p$-values for the comparison between island-based search and the single-population baseline.}
\label{tab:uci-loss}
\footnotesize
\setlength{\tabcolsep}{3pt}
\resizebox{\columnwidth}{!}{%
\begin{tabular}{lcccc}
\toprule
Setting & Breast Cancer & Iris & Seeds & Wine \\
\midrule
Single population & \textbf{0.352 $\pm$ 0.004} & \textbf{0.031 $\pm$ 0.007} & \textbf{0.073 $\pm$ 0.029} & \textbf{0.042 $\pm$ 0.018} \\
\midrule
Mesh $2\times3$ & 0.359 $\pm$ 0.003 & 0.036 $\pm$ 0.009 & 0.131 $\pm$ 0.036 & 0.099 $\pm$ 0.034 \\
Ring & 0.360 $\pm$ 0.004 & 0.043 $\pm$ 0.013 & 0.133 $\pm$ 0.031 & 0.091 $\pm$ 0.033 \\
Fully connected & 0.361 $\pm$ 0.005 & 0.041 $\pm$ 0.010 & 0.122 $\pm$ 0.029 & 0.103 $\pm$ 0.040 \\
Star & 0.360 $\pm$ 0.005 & 0.043 $\pm$ 0.012 & 0.132 $\pm$ 0.035 & 0.105 $\pm$ 0.032 \\
Random (1--5) & 0.361 $\pm$ 0.003 & 0.041 $\pm$ 0.010 & 0.132 $\pm$ 0.038 & 0.122 $\pm$ 0.035 \\
\midrule
Topologies, KW $p$ & 0.95 & 0.69 & 0.96 & 0.34 \\
Islands vs.\ single, Friedman $p$ & 0.0007 & 0.001 & 0.007 & 0.0005 \\
\bottomrule
\end{tabular}%
}
\end{table}

\begin{table}[!ht]
\centering
\caption{Best fitness accuracy per run on UCI benchmarks (mean $\pm$ standard deviation; higher is better).}
\label{tab:uci-acc}
\footnotesize
\setlength{\tabcolsep}{4pt}
\resizebox{\columnwidth}{!}{%
\begin{tabular}{lcccc}
\toprule
Setting & Breast Cancer & Iris & Seeds & Wine \\
\midrule
Single population & \textbf{0.991 $\pm$ 0.003} & \textbf{0.994 $\pm$ 0.002} & \textbf{0.980 $\pm$ 0.012} & \textbf{0.995 $\pm$ 0.004} \\
\midrule
Mesh $2\times3$ & 0.990 $\pm$ 0.003 & 0.992 $\pm$ 0.005 & 0.958 $\pm$ 0.020 & 0.974 $\pm$ 0.011 \\
Ring & 0.990 $\pm$ 0.003 & 0.991 $\pm$ 0.006 & 0.959 $\pm$ 0.020 & 0.974 $\pm$ 0.013 \\
Fully connected & 0.989 $\pm$ 0.005 & 0.992 $\pm$ 0.003 & 0.964 $\pm$ 0.015 & 0.973 $\pm$ 0.014 \\
Star & 0.989 $\pm$ 0.004 & 0.990 $\pm$ 0.004 & 0.963 $\pm$ 0.014 & 0.973 $\pm$ 0.012 \\
Random (1--5) & 0.990 $\pm$ 0.003 & 0.992 $\pm$ 0.005 & 0.957 $\pm$ 0.019 & 0.968 $\pm$ 0.011 \\
\bottomrule
\end{tabular}%
}
\end{table}

\paragraph{Migration topology has no statistically detectable effect.}
Across all four datasets, the Kruskal--Wallis tests reveal no statistically significant differences among the five island topologies ($p=0.34$--$0.96$). Their mean losses are also broadly comparable, although the magnitude of the differences varies by dataset. For Wine, for example, the ring achieves a mean loss of $0.091 \pm 0.033$, compared with $0.122 \pm 0.035$ for the random topology. These results suggest that, under the evaluated configuration and computational budget, the choice of migration topology has limited influence on the final fitness. This finding is consistent with the relatively small island network, in which migration paths are short.

\paragraph{The single-population baseline performs better at the evaluated budget.}
The single-population configuration achieves the lowest mean loss on all four datasets, with significant overall differences in the reported Friedman tests ($p \leq 0.007$). The gap is particularly pronounced on Seeds, where island-based mean losses are approximately $1.7$--$1.8$ times the baseline loss, and Wine, where they are approximately $2.2$--$2.9$ times the baseline loss. Holm-corrected pairwise tests indicate significant differences between the baseline and each island topology on Breast Cancer, Seeds, and Wine ($p<0.01$), but not on Iris ($p=0.10$--$0.24$). The island runs also produce smaller evolved circuits, with 9--15 enabled gates compared with 16--20 for the single-population runs. This pattern is consistent with slower convergence or reduced opportunities for genome improvement within individual islands at the evaluated budget.

\paragraph{Accuracy is less discriminative than loss on these benchmarks.}
The accuracy results are consistent with the loss comparisons but show smaller differences on some datasets. All configurations achieve accuracy of at least $0.989$ on Breast Cancer and $0.990$ on Iris, suggesting that accuracy alone provides limited resolution for distinguishing search configurations on these benchmarks. Larger differences emerge on Seeds, where the baseline achieves $0.980 \pm 0.012$ compared with $0.957$--$0.964$ for the island topologies, and Wine, where the baseline achieves $0.995 \pm 0.004$ compared with $0.968$--$0.974$. These results indicate that fitness loss provides a more informative measure of solution quality in this experiment, particularly when accuracy is near saturation.

\subsection{Case Study: Behaviour of Individual Islands}
\label{sec:uci-islands}

To investigate why migration topology has no detectable effect on final fitness (Section~\ref{sec:uci-topology}), we examine island-level search dynamics across all 196 six-island runs on the four UCI benchmarks. Each run comprises six islands of 20 genomes, evaluates 1{,}000 genomes, and uses one of five migration topologies, with 8--10 random seeds per configuration. For each genome, we record its island of origin, generation mechanism (mutation, intra-island crossover, or inter-island crossover), acceptance status, and parent lineage. Unless otherwise specified, results are summarized as mean $\pm$ standard deviation across runs.

\begin{table}[t]
\centering
\caption{Within-run island statistics. Loss and accuracy summarize the best-performing genome on each island. A global-best event is an insertion that improves the best loss observed so far in the run.}
\label{tab:uci-islands}
\footnotesize
\setlength{\tabcolsep}{4pt}
\resizebox{\columnwidth}{!}{%
\begin{tabular}{lcccc}
\toprule
 & Breast Cancer & Iris & Seeds & Wine \\
\midrule
Best island loss & 0.360 $\pm$ 0.004 & 0.041 $\pm$ 0.011 & 0.130 $\pm$ 0.033 & 0.104 $\pm$ 0.035 \\
Median island loss & 0.364 $\pm$ 0.004 & 0.048 $\pm$ 0.013 & 0.146 $\pm$ 0.035 & 0.129 $\pm$ 0.038 \\
Worst island loss & 0.367 $\pm$ 0.004 & 0.056 $\pm$ 0.016 & 0.156 $\pm$ 0.035 & 0.154 $\pm$ 0.040 \\
Worst-to-best gap (\%) & 2 $\pm$ 1 & 38 $\pm$ 26 & 22 $\pm$ 19 & 55 $\pm$ 36 \\
Best island accuracy & 0.990 $\pm$ 0.004 & 0.991 $\pm$ 0.005 & 0.959 $\pm$ 0.018 & 0.972 $\pm$ 0.012 \\
Worst island accuracy & 0.984 $\pm$ 0.004 & 0.982 $\pm$ 0.009 & 0.945 $\pm$ 0.022 & 0.953 $\pm$ 0.015 \\
\midrule
Global-best events & 16.0 $\pm$ 3.6 & 17.8 $\pm$ 3.8 & 16.8 $\pm$ 4.2 & 15.9 $\pm$ 2.9 \\
Islands with a global best & 5.5 $\pm$ 0.6 & 5.6 $\pm$ 0.6 & 5.4 $\pm$ 0.7 & 5.4 $\pm$ 0.7 \\
Share held by top island & 0.35 $\pm$ 0.09 & 0.34 $\pm$ 0.09 & 0.36 $\pm$ 0.09 & 0.35 $\pm$ 0.09 \\
Lead changes & 11.7 $\pm$ 3.3 & 12.7 $\pm$ 3.2 & 11.8 $\pm$ 3.6 & 11.0 $\pm$ 2.7 \\
\bottomrule
\end{tabular}%
}
\end{table}

\paragraph{Search leadership is distributed across islands.}
Island performance varies within individual runs, with the worst island's loss exceeding the best island's loss by 2\% on Breast Cancer and 55\% on Wine; the corresponding accuracy gaps range from 0.006 to 0.019 (Table~\ref{tab:uci-islands}). Despite these differences, no single island consistently dominates the search. Each run records approximately 16--18 global-best events, with 5.4--5.6 of the six islands contributing at least one. The most productive island accounts for only 34--36\% of these events, and leadership changes 11--13 times per run. The final best genome also emerges late in the search, at insertion $915 \pm 96$ out of 1{,}014, and its location is consistent with a uniform distribution across islands ($\chi^2$, $p=0.26$). Even in the star topology, the hub contains the final best genome in only 3 of 39 runs. Together, these observations indicate that search progress is distributed across islands rather than only driven by a single location.

\begin{table}[t]
\centering
\caption{Productivity of each genome-generation mechanism, pooled over all 196 runs.}
\label{tab:uci-origin}
\footnotesize
\setlength{\tabcolsep}{4pt}
\resizebox{\columnwidth}{!}{%
\begin{tabular}{lcccc}
\toprule
Origin & Offspring (\%) & Accepted (\%) & New bests / 100 & Final best (\%) \\
\midrule
Mutation & 74.1 $\pm$ 1.8 & 78.4 $\pm$ 2.3 & 1.65 $\pm$ 0.43 & 61.7 \\
Intra-island xover & 12.5 $\pm$ 1.1 & 57.9 $\pm$ 7.1 & 1.58 $\pm$ 1.17 & 15.8 \\
Inter-island xover & 13.4 $\pm$ 1.4 & 60.7 $\pm$ 7.4 & 1.61 $\pm$ 1.10 & 22.4 \\
\bottomrule
\end{tabular}%
}
\end{table}

\paragraph{Inter-island crossover contributes competitive offspring.}
Inter-island crossover accounts for 13.4\% of offspring and produces global-best improvements at a rate comparable to mutation and intra-island crossover (approximately 1.6 new bests per 100 offspring; $\chi^2$, $p=0.70$; Table~\ref{tab:uci-origin}). However, crossover offspring are accepted less frequently than mutants: 57.9\% for intra-island crossover and 60.7\% for inter-island crossover, compared with 78.4\% for mutation. Despite this lower acceptance rate, inter-island crossover accounts for 22.4\% of final-best genomes, compared with 61.7\% for mutation and 15.8\% for intra-island crossover. Thus, migration-mediated recombination contributes to high-quality solutions even though its offspring are not accepted as frequently as mutants.

\paragraph{Topology affects lineage mixing more than final fitness.}
The ancestry of the final best genome spans an average of $4.6 \pm 1.5$ islands, with all six islands represented in 44\% of runs. The extent of mixing nevertheless depends on topology (Table~\ref{tab:uci-mixing}). Fully connected networks yield broader lineages than ring and star networks ($5.4 \pm 1.2$ versus $4.2$ islands; Kruskal--Wallis, $p=0.001$; pairwise Mann--Whitney tests, $p \leq 0.0003$). The star topology also has fewer islands contributing global-best improvements than the mesh ($5.2 \pm 0.8$ versus $5.7 \pm 0.5$; Kruskal--Wallis, $p=0.006$). However, broader lineage mixing does not correspond to better final fitness: neither the number of islands represented in the final-best lineage nor the number of inter-island crossovers in that lineage is significantly associated with within-dataset loss rank (Spearman $\rho=-0.04$, $p=0.57$, and $\rho=-0.03$, $p=0.70$, respectively). These results suggest that, under the evaluated conditions, even sparser topologies provide sufficient exchange for useful genetic material to contribute to the best solution. Additional mixing in denser networks changes lineage composition but does not yield a measurable improvement in final fitness.

\subsection{Case Study: Operators and Gate Types}
\label{sec:uci-operators}

We investigate the contributions of variation operators to evolutionary search and characterize the gate types retained in high-quality circuits. The analysis covers all 234 UCI runs, comprising 196 island-based runs and 38 single-population runs, with a budget of 1{,}000 genomes per run (237{,}276 evaluated genomes in total). Each mutation applies one to three operators sampled according to their selection weights, while crossover is applied at a tuned rate. Of the 29 available gate types, 12 are parametric (\texttt{rx}, \texttt{ry}, \texttt{rz}, \texttt{p}, \texttt{u}, \texttt{crx}, \texttt{cry}, \texttt{crz}, \texttt{cp}, \texttt{rxx}, \texttt{ryy}, and \texttt{rzz}), and 17 are static, including \texttt{x}, \texttt{h}, \texttt{s}, \texttt{t}, \texttt{cx}, \texttt{cz}, \texttt{swap}, \texttt{iswap}, \texttt{ccx}, and \texttt{cswap}. Results are reported as mean $\pm$ standard deviation across runs.

\paragraph{Operator frequency and effectiveness differ.}
The \emph{add gate} operator accounts for approximately 56\% of offspring (Table~\ref{tab:uci-ops}), consistent with its higher selection weight and the observed association between larger circuits and lower loss. Among mutation operators, \emph{clone} and \emph{add gate} produce the most global-best improvements, at $2.05 \pm 1.18$ and $1.97 \pm 0.70$ per 100 offspring, respectively. By contrast, \emph{disable gate} has the lowest acceptance rate among the mutation operators ($64.7 \pm 12.4\%$, compared with $74.3 \pm 13.1\%$ for \emph{add gate}; Wilcoxon $p < 10^{-30}$) and produces relatively few global-best improvements ($1.18 \pm 1.12$ per 100 offspring). This pattern suggests that, under the evaluated search conditions, adding or preserving useful circuit structure is generally more productive than removing gates.

Crossover operators show a different pattern. Their offspring improve on the best parent in only 21--25\% of cases, compared with 40--52\% for mutation operators. Nevertheless, $n$-ary crossover achieves the highest global-best improvement rate of any operator ($2.83 \pm 1.87$ per 100 offspring), with paired Wilcoxon tests indicating higher rates than \emph{add gate}, \emph{clone}, and the other crossover operators ($p < 10^{-6}$). Binary and exponential crossover yield lower improvement rates of approximately 1.3 and 1.1 per 100 offspring, respectively. These results distinguish immediate offspring quality from contribution to the overall search: although crossover offspring do not outperform their best parent often, $n$-ary crossover can still produce valuable global improvements.

\begin{table}[t]
\centering
\caption{Percentage of parametric gates among enabled gates and gate counts in the final best genome for each run.}
\label{tab:uci-param}
\footnotesize
\setlength{\tabcolsep}{4pt}
\resizebox{\columnwidth}{!}{%
\begin{tabular}{lcccc}
\toprule
 & Breast Cancer & Iris & Seeds & Wine \\
\midrule
Gate pool (12 of 29) & 41.4 & 41.4 & 41.4 & 41.4 \\
Added by \textit{add gate} & 39.8 $\pm$ 20.8 & 43.2 $\pm$ 18.7 & 37.9 $\pm$ 17.9 & 41.7 $\pm$ 15.5 \\
All evaluated genomes & 44.9 $\pm$ 7.4 & 41.8 $\pm$ 7.0 & 47.0 $\pm$ 7.4 & 49.4 $\pm$ 7.3 \\
Accepted genomes & 45.5 $\pm$ 7.3 & 42.4 $\pm$ 7.1 & 47.7 $\pm$ 7.3 & 50.1 $\pm$ 7.3 \\
Final best genome & 48.0 $\pm$ 19.3 & 45.8 $\pm$ 15.0 & 54.4 $\pm$ 15.6 & 54.5 $\pm$ 17.0 \\
\midrule
Parametric gates in final best & 5.9 $\pm$ 3.2 & 6.1 $\pm$ 2.6 & 7.2 $\pm$ 3.5 & 7.1 $\pm$ 4.3 \\
Static gates in final best & 6.0 $\pm$ 2.9 & 7.2 $\pm$ 3.0 & 5.6 $\pm$ 2.4 & 5.3 $\pm$ 2.5 \\
\bottomrule
\end{tabular}%
}
\end{table}

\paragraph{Evolution favours parametric gates, but retains static gates.}
The proportion of parametric gates introduced by \emph{add gate} is broadly consistent with their 41.4\% share of the available gate pool (Table~\ref{tab:uci-param}). Their representation increases among evaluated and accepted genomes, and is highest in the final best genomes. The reported pooled analysis finds that parametric gates account for $45.8 \pm 7.8\%$ of evaluated gates and $50.7 \pm 17.2\%$ of gates in final best genomes (Wilcoxon $p=4\times10^{-8}$ for the final-best versus population comparison). Dataset-level comparisons are significant for Iris, Seeds, and Wine ($p \leq 0.03$), but not Breast Cancer ($p=0.09$). The increase is particularly pronounced on Seeds and Wine, where final best genomes contain an average of 7.2 and 7.1 parametric gates, respectively, compared with 5.6 and 5.3 static gates. On Wine, the parametric share of accepted genomes also rises over the course of the search, from approximately 44\% in the first tenth of insertions to 52\% in the last tenth. These patterns are consistent with selection favouring parametric gates, although the magnitude of that preference varies across datasets.

\begin{table}[t]
\centering
\caption{Gate classes by arity and type: percentage of enabled gates in all evaluated genomes and final best genomes, and the pooled enrichment ratio (final best / all genomes).}
\label{tab:uci-gateclass}
\footnotesize
\setlength{\tabcolsep}{4pt}
\resizebox{\columnwidth}{!}{%
\begin{tabular}{lccc}
\toprule
Gate class & All genomes & Final best & Enrichment \\
\midrule
1-qubit static & 19.1 $\pm$ 5.3 & 14.8 $\pm$ 10.7 & 0.82 \\
1-qubit parametric & 18.5 $\pm$ 5.5 & 19.3 $\pm$ 12.6 & 1.08 \\
2-qubit static & 23.4 $\pm$ 6.6 & 20.7 $\pm$ 11.7 & 0.87 \\
2-qubit parametric & 27.2 $\pm$ 6.7 & 31.4 $\pm$ 14.5 & 1.15 \\
3-qubit static & 11.8 $\pm$ 5.7 & 13.8 $\pm$ 13.7 & 1.06 \\
\bottomrule
\end{tabular}%
}
\end{table}

\paragraph{Gate arity and parameterization shape the final circuits.}
The proportion of parametric gates alone is only weakly associated with circuit loss within runs (mean Spearman $\rho=-0.04$ to $-0.10$ across datasets). In contrast, the numbers of parametric and static gates are each strongly associated with lower loss ($\rho \approx -0.6$ for each), while total gate count has an association of approximately $\rho=-0.7$ (all $p<10^{-10}$). These relationships suggest that circuit size and composition are more informative than parametric-gate proportion alone; they do not, however, establish that adding gates directly causes lower loss.

The class-level enrichment analysis further indicates that two-qubit parametric gates are the most enriched class in final best genomes (ratio 1.15), followed by single-qubit parametric gates (1.08) and three-qubit static gates (1.06). Examples include \texttt{cry} (1.32) and \texttt{crx} (1.27) among two-qubit parametric gates, \texttt{ry} (1.23) among single-qubit parametric gates, and \texttt{cswap} (1.25) among three-qubit static gates. Single-qubit static gates are depleted overall (0.82), including \texttt{h} (0.58) and \texttt{y} (0.69). Thus, the evolved circuits favour some parameterized interactions without eliminating static operations, which may provide useful fixed transformations and entangling structure. Finally, the parametric-gate share of final best genomes does not differ significantly between island and single-population runs (Mann--Whitney $p \geq 0.19$ for each dataset), suggesting that this compositional pattern is robust to the population configuration under the tested conditions.

\section{System Benchmark Details}
\label{sec:appendix:system-results}

\subsection{Storage Backend Performance}
\label{sec:results:storage}

The dashboard described in Section~\ref{sec:architecture} requires that every evaluated genome, along with the search history, remain queryable while a search is still running. To determine whether a single SQLite archive can serve that role without slowing the search itself, genomes from two completed EXAQC runs were replayed through both storage strategies: the per-genome files written previously, and a single SQLite~\cite{sqlite} archive, stored in the SQLite Archive format~\cite{sqlar}, in which each genome is committed in its own transaction, exactly as the master process would write it. Both strategies were measured on the local SSD of a 2024 16 inch Macbook Pro laptop with an M4 Max CPU an 64 GB RAM. Table~\ref{tab:storage-write} reports the resulting per-genome write cost, file count and total size.

\begin{table}[t]
\centering
\caption{Per-genome write cost and storage footprint for loose files and a single SQLite archive. Each walker2d genome comprises a 78~KB JSON serialization and a 93~KB architecture diagram; each wine genome comprises 5~KB of JSON and a 58~KB diagram. The 20k walker2d run produces 60,000 loose files against a single archive file.}
\label{tab:storage-write}
\setlength{\tabcolsep}{5pt}
\begin{tabular}{lrrrr}
\toprule
 & \multicolumn{2}{c}{Loose files} & \multicolumn{2}{c}{SQLite archive} \\
\cmidrule(lr){2-3}\cmidrule(lr){4-5}
Run & ms/genome & Size & ms/genome & Size \\
\midrule
walker2d, 20k            & 0.18 & 3.4~GB & 2.60 & 2.1~GB \\
walker2d, 20k, no diagrams & ---  & ---    & 0.90 & 372~MB \\
wine, 20k                & 0.18 & 1.3~GB & 1.30 & 1.0~GB \\
\bottomrule
\end{tabular}
\end{table}

In the 20k Walker2d replay, median commit times for the first and last 1,000 genomes were 2.69 and 2.67~ms, respectively. Reading and parsing all 20k Walker2d genomes took 5.5~s from the archive and 4.9~s from loose files. Varying SQLite's journal mode, synchronization level, and page size changed write time by less than 0.2~ms per genome.

The few milliseconds per genome must be weighed against what a save already costs. Rendering the architecture diagram dominates, at roughly 0.44~s per genome, making the archive write approximately 0.6\% of the existing cost.
% TODO: This 0.44~s figure is estimated from five log samples; re-measure before the camera-ready version.
 Compression should be applied selectively: zlib spends 1.2--1.7~ms per diagram for only $1.1\times$ reduction, whereas JSON compresses $4.1\times$ at level~1 in 0.23~ms, and $4.6\times$ at level~6 in 0.70~ms. Since diagrams account for 82\% of the walker2d archive, rendering them on demand in the dashboard instead of storing them shrinks the archive from 2.1~GB to 372~MB and reduces the write cost from 2.6 to 0.9~ms per genome, while also removing the 0.44~s rendering cost from the search itself.

Two configuration details matter when the archive is written to a shared cluster file system. First, SQLite's default rollback journal creates and deletes a journal file on every commit, reintroducing precisely the per-genome metadata traffic that motivated consolidating the output; a persistent or truncating journal avoids this, and write-ahead logging (WAL) cannot be used because it relies on shared memory unavailable on network file systems. Second, concurrent reading by the dashboard can stall the writer: with a truncating journal, a reader partway through a scan caused a commit to fail with \texttt{database is locked} after a one-second timeout, whereas the same commit completed in 0.1~ms under WAL. The search therefore uses WAL when writing to a local disk, and on shared file systems combines a generous busy timeout with commit retries, while the dashboard and analysis tools issue only short read transactions. Finally, these measurements provide very strong performance for loose files, since creating a file on a local SSD is nearly free; however on Lustre or GPFS each create is a round trip to a shared metadata server, which is the cost this design eliminates.
% TODO: Repeat Table~\ref{tab:storage-write} on the cluster's shared file system if time permits --- those are the numbers reviewers will ask about.

\subsection{Genome Serialization Formats}
\label{sec:results:serialization}

Because genomes are both stored in the archive and exchanged between the master and worker processes, we also evaluated whether a compact binary serialization would outperform the human-readable JSON currently stored and the pickled dictionaries currently sent over MPI. Over 50 walker2d genomes, MessagePack~\cite{msgpack} proved essentially indistinguishable from the pickle format~\cite{python-pickle} already used for MPI messages~\cite{mpi_1} (16.6 against 15.5~KB per genome, both encoding in under 0.03~ms), while Protocol Buffers~\cite{protobuf} is roughly an order of magnitude slower to encode, as building messages field by field in Python outweighs the smaller payload. The differences are invisible at the scale of the search: a full MPI round trip of a walker2d genome takes 65~$\mu$s, of which only about 3~$\mu$s is data transfer, against evaluation times of 10~s per walker2d genome. For the archive, a binary format would save roughly 8~KB per compressed genome, or 160~MB across 20k genomes --- an order of magnitude less than the diagrams discussed above. Most of the payload is weights rather than format overhead: written as decimal text, weights constitute about 68\% of a walker2d genome's JSON.

The binary formats also carry qualitative costs. Protocol Buffers assumes a fixed schema, which EXAQC genomes do not have --- fitness keys, metadata, and encoder and decoder constructor arguments all differ by task and by class --- and its schema-free \texttt{Struct} alternative coerces every number to a float, which breaks reconstruction unless every reader re-casts them. MessagePack round-trips genomes exactly, but abandons human-readable storage, on which genome refinement, evaluation, visualization, the analysis scripts and direct inspection of the archive with the \texttt{sqlite3} command-line tool all depend. We therefore retain JSON in the archive, where zlib already reduces a walker2d genome from 73.9~KB to approximately 18~KB, and pickle over MPI. Should serialization ever appear in a profile, orjson~\cite{orjson} provides a twelvefold speedup while remaining JSON, and moving weight storage to NumPy~\cite{numpy} arrays would benefit every format. Per-format sizes and timings are given in the supplementary material.

\subsection{Cost of the Agent Interface}
\label{sec:results:tools}

An agent-facing tool is subject to a constraint a human-facing one is not: its answer must fit in a context window, and every token it returns competes with the reasoning the model still has to do. Table~\ref{tab:mcp-cost} in the Results reports median call latency and result size for the tools of Section~\ref{sec:architecture:mcp}, measured on a 20,000-genome archive.

The measured calls returned in tens of milliseconds or less. Response sizes varied substantially across tools. The results divide sharply into aggregates, which cost a few hundred tokens regardless of how large the run is, and per-genome listings, which grow with what is asked for: fifty genome rows already cost about 5,000 tokens and two hundred cost nearly 12,000. For comparison, the un-aggregated series behind the dashboard's progress chart --- every genome's fitness for one run --- serializes to 1.8~MB, on the order of 461,000 tokens, which is why no tool returns it. The same question asked as an aggregate, \texttt{fitness\_summary}, costs 148 tokens, and the downsampled \texttt{progress\_series} 135. This is the quantitative case for an aggregate-first interface: the useful answers are three orders of magnitude smaller than the underlying data, and only a deliberately capped interface keeps them that way.

\subsection{Query Scaling}
\label{sec:results:scaling}

Table~\ref{tab:query-scaling} reports query times for runs of 1,000 and 20,000 genomes.

\begin{table}[t]
\centering
\caption{Median query latency (ms) by run size, over five runs of each query. The two ranking rows differ only in how the loss is read: from the indexed generated column added in format version 2, or from the stored fitness JSON as older archives require.}
\label{tab:query-scaling}
\setlength{\tabcolsep}{6pt}
\begin{tabular}{lrr}
\toprule
Query & 1k & 20k \\
\midrule
Filtered count                      & 0.030 & 0.775 \\
Top-10 by loss (indexed column)     & 0.006 & 0.006 \\
Top-10 by loss (\texttt{json\_extract}) & 0.224 & 4.436 \\
Operator insertion rates            & 0.245 & 5.847 \\
Median loss                         & 0.013 & 0.183 \\
Lineage, depth 5                    & 0.041 & 0.048 \\
\texttt{fitness\_summary} tool      & 1.556 & 28.351 \\
\texttt{list\_genomes} tool (50)    & 0.853 & 6.976 \\
\bottomrule
\end{tabular}
\end{table}

The indexed top-10 query took 6~$\mu$s at both sizes. Reading the ranking value from stored JSON took 0.224~ms at 1k genomes and 4.436~ms at 20k genomes. The depth-5 ancestry query also changed little, from 0.041 to 0.048~ms, using indexed parent links. At 20k genomes, \texttt{fitness\_summary} took 28.351~ms and \texttt{list\_genomes} took 6.976~ms for 50 rows.

\begin{table}[!ht]
\centering
\caption{Median latency of a grouped cross-run query as the number of runs grows, each run holding 1,000 genomes.}
\label{tab:rollup-scaling}
\setlength{\tabcolsep}{7pt}
\begin{tabular}{lrrrrrrr}
\toprule
Runs & 1 & 2 & 4 & 8 & 16 & 32 & 64 \\
\midrule
Genomes & 1k & 2k & 4k & 8k & 16k & 32k & 64k \\
Latency (ms) & 2.2 & 4.1 & 8.0 & 16.6 & 31.6 & 63.7 & 130.4 \\
\bottomrule
\end{tabular}
\end{table}

Queries spanning several runs face a different limit. The obvious implementation, attaching each run's archive to one connection, is not available: SQLite's maximum number of attached databases is fixed when the library is compiled~\cite{sqlite-limits}, and the runtime limit can only be lowered below it. On the machine used here (SQLite 3.53.4) that maximum is ten, so at most nine runs could ever be joined this way. The interface therefore copies each run's summary rows into a single in-memory database. Table~\ref{tab:rollup-scaling} shows that cost growing linearly at roughly 2~ms per thousand-genome run, so a 64-run comparison --- well beyond the ten-run ceiling that attaching would impose --- completes in 130~ms.

\section{Walker2d Case Study - Further Results}
\label{sec:appendix:walker2d}

\paragraph{Run setup.}
The exploration covers 30 \texttt{Walker2d-v5} runs, with five seeds for each of six topologies. Each run used 20 islands of five genomes, island extinction, and six-qubit policies. Offspring received 20 PPO training episodes. Fitness was the mean return over 30 greedy evaluation episodes. Runs ended after 17{,}356--31{,}305 insertions, spanning about 93--229 wall-clock hours. We used the smallest insertion count as the matched budget. The aggregate statistics below were computed separately from the same archives.

%The two prompts in Figure~\ref{fig:w-prompts} \travis{fix!} summarize recorded MCP calls.

\begin{figure}[tbp]
  \centering
  \includegraphics[width=\linewidth]{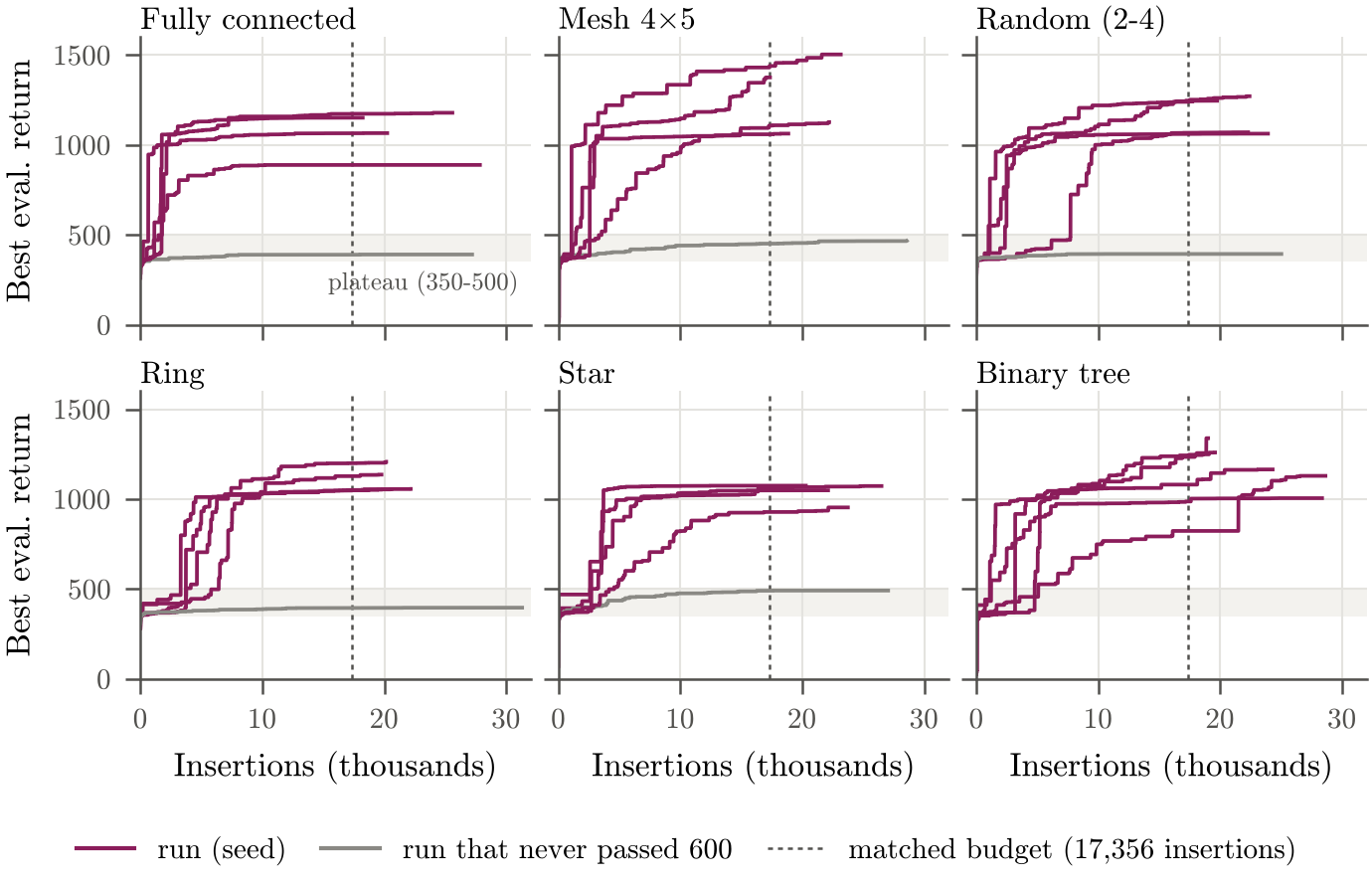}
  \caption{Best evaluation return so far by insertion, with five runs per topology. Grey traces never passed 600. The shaded band marks returns from 350 to 500, and the dashed line marks the matched budget of 17{,}356 insertions.}
  \label{fig:w-progress}
\end{figure}

\paragraph{Progress and stalled runs.}
The final best returns ranged from 392 to 1{,}504, with a median of 1{,}072. The Kruskal--Wallis tests gave $p=0.74$ at the matched budget and $p=0.48$ at run end. After that comparison, the agent queried the five runs that ended below 500 and used the best mesh run as a reference. Between 65\% and 85\% of the genomes in the five runs returned 350--500. None passed 600 despite running for at least 25{,}000 insertions, and each used a different topology. The other 25 runs first passed 600 after a median of 2{,}593 insertions (range 640--7{,}722). Figure~\ref{fig:w-progress} shows when those runs pulled away from the 350--500 band.

\begin{figure}[tbp]
  \centering
  \includegraphics[width=\linewidth]{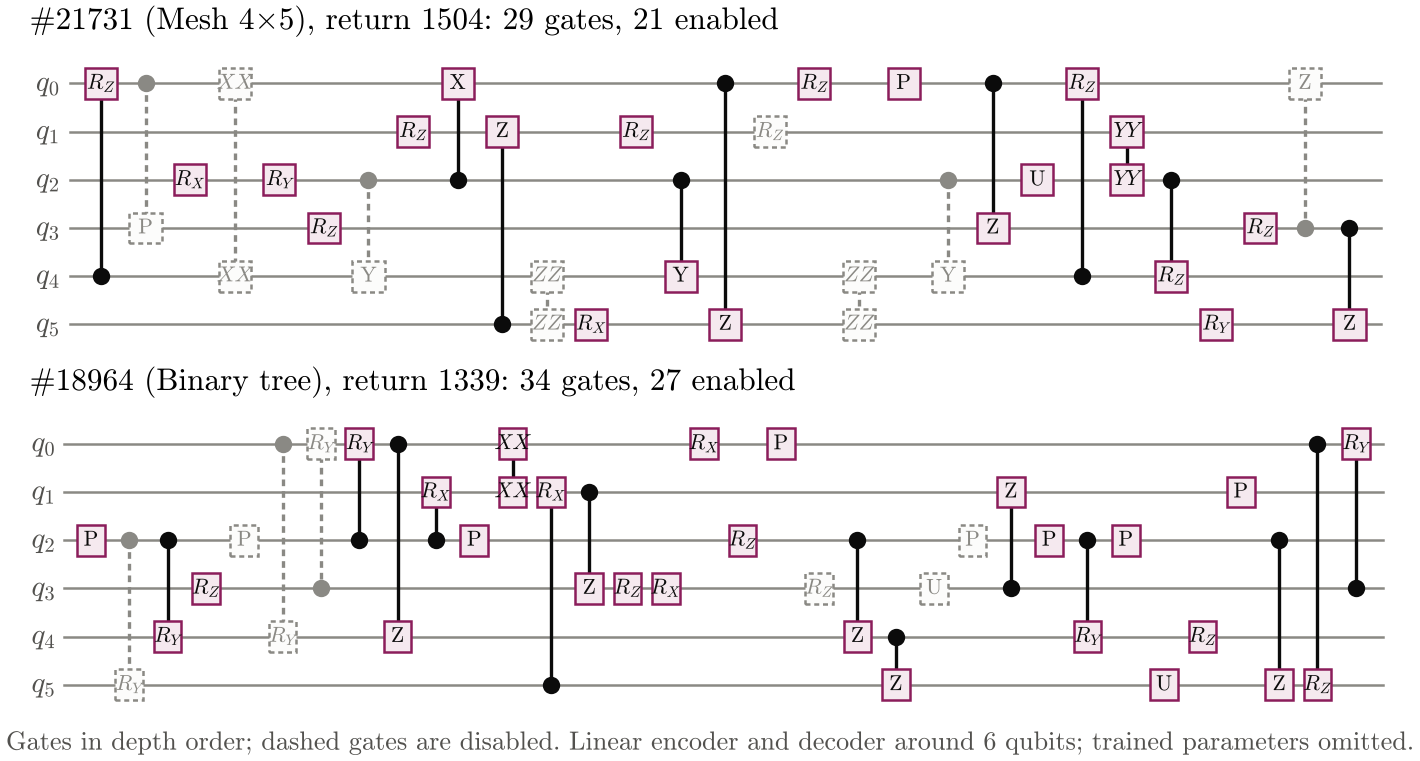}
  \caption{Circuits of the two winning genomes traced in
  Figure~\ref{fig:w-lineage}. Dashed gates are disabled.}
  \label{fig:w-genomes}
\end{figure}

\paragraph{Recovering and comparing lineages.}
The lineage tool returned the error \texttt{no such column: final\_metrics} on the format-7 archive.
\texttt{genome\_parents} was queried by the agent with guarded recursive SQL to count unique ancestors and their islands. It recovered the ancestry of mesh run \texttt{2d\_mesh\_4x5\_2}, genome \#21731, and binary-tree run \texttt{tree\_2\_1}, genome \#18964 (Figure~\ref{fig:w-lineage}). The corresponding circuits have 21 and 27 enabled gates (Figure~\ref{fig:w-genomes}).

\begin{figure}[tbp]
  \centering
  \includegraphics[width=\linewidth]{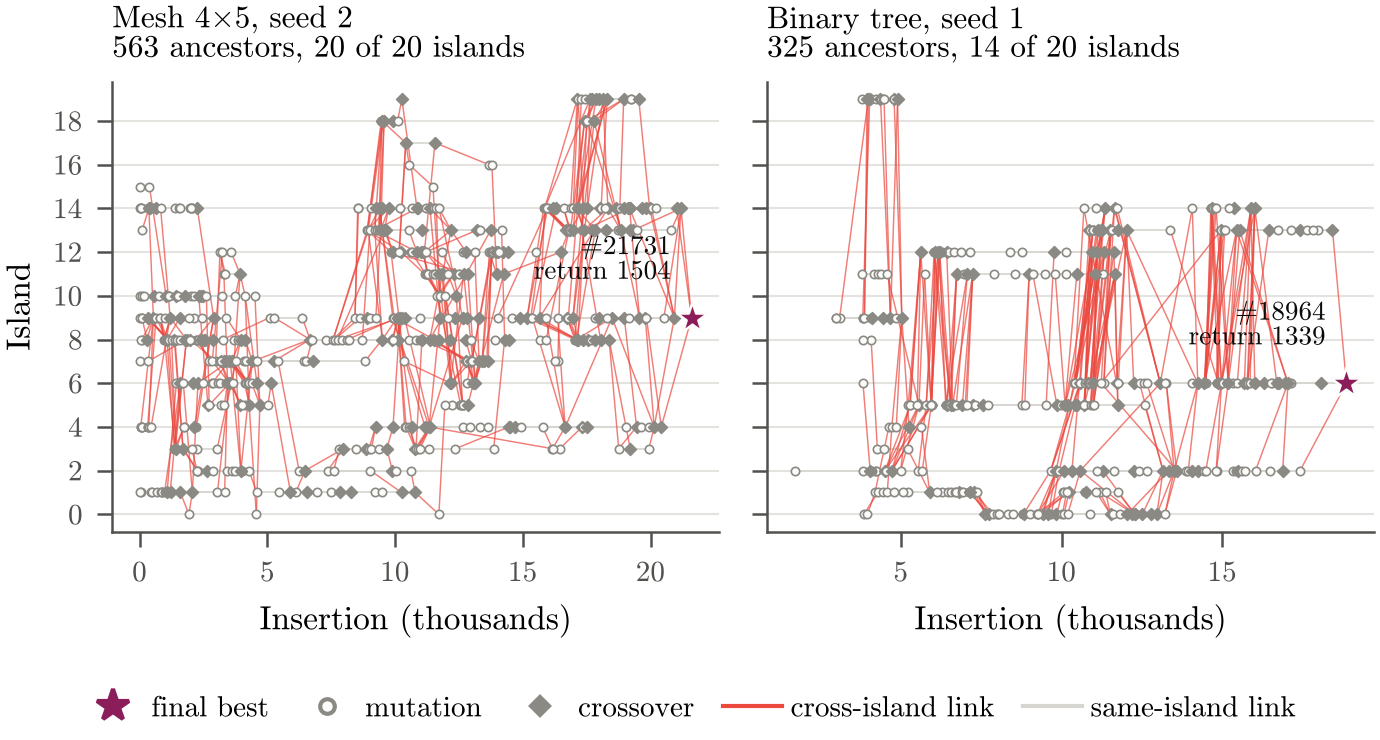}
  \caption{Lineage breadth and size for the best genome of each run. Points denote runs and horizontal bars mark topology means.}
  \label{fig:w-lineage-topology}
\end{figure}

Across all runs, the mean number of islands represented in the best genome's ancestry was 20.0 for fully connected and mesh, 19.8 for random, 15.4 for star, 13.2 for ring, and 11.6 for the binary tree (Figure~\ref{fig:w-lineage-topology}). The first three topologies averaged 714--970 ancestors, while the other three averaged 248--297. The number of contributing islands varied across topologies (Kruskal--Wallis $p<0.001$). Its correlation with final return was close to zero (Spearman $\rho=0.01$, $p=0.97$). The two lineages in the main text illustrate individual runs.

\paragraph{Inherited policies and PPO training.}
We compared each offspring's fitness with the return recorded before PPO training. Fitness exceeded the inherited return for 93\% of offspring starting below 250, 15\% of those starting at 1{,}000--1{,}250, and 4\% of those starting at 1{,}250 or higher. For 26 of the 30 final best genomes, the recorded fitness did not exceed the pre-training return. These comparisons describe gains observed over the recorded training window. Structural changes and inherited weights are both reflected in the pre-training policy.

\begin{figure}[tbp]
  \centering
  \includegraphics[width=\linewidth]{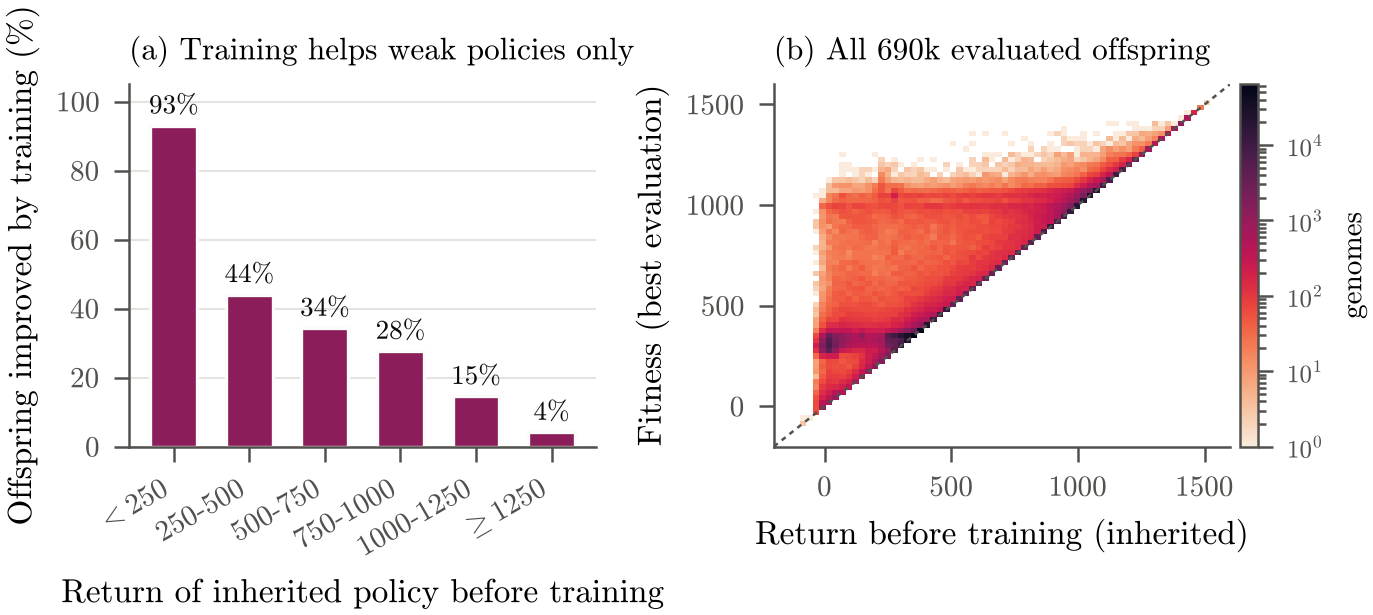}
  \caption{Fitness relative to inherited return. (a)~Share of offspring whose fitness exceeded their pre-training return, by inherited-return band. (b)~Pre-training return against recorded fitness. Points on the diagonal have equal returns.}
  \label{fig:w-inheritance}
\end{figure}

\begin{figure}[tbp]
  \centering
  \includegraphics[width=0.70\linewidth]{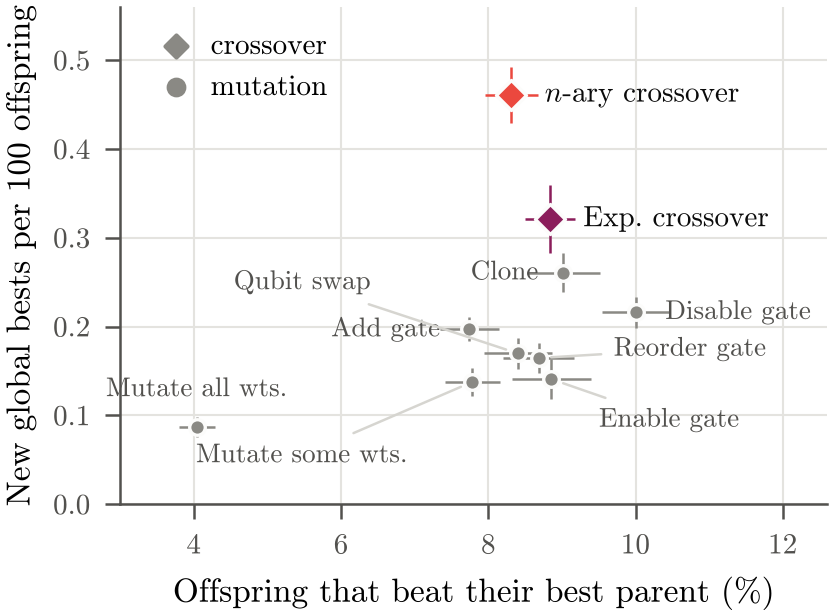}
  \caption{New global bests per 100 offspring and the percentage
  that beat their best parent, by operator. Error bars are
  standard errors across runs. Binary crossover was disabled.}
  \label{fig:w-operators}
\end{figure}

\paragraph{Operator outcomes.}
The agent used \texttt{operator\_insertion\_rates} to inspect the best mesh run. In that run, $n$-ary crossover produced 15 global bests from 4{,}588 offspring, and add-gate mutation produced 20 from 15{,}267. Averaging rates across all 30 runs, $n$-ary crossover produced the most new global bests per 100 offspring ($0.46\pm0.17$, mean $\pm$ standard deviation), followed by exponential crossover ($0.32\pm0.21$). Whole-weight mutation produced $0.09\pm0.06$. Across operators, 4--10\% of offspring beat their best parent on average (Figure~\ref{fig:w-operators}).

\paragraph{Archive costs.}
A separate 20{,}000-genome Walker2d replay evaluated archive storage and retrieval. Rendering circuit diagrams on demand reduced the SQLite footprint from 2.1~GB to 372~MB and write time from 2.60 to 0.90~ms per genome. The loose-file and serialization comparisons are reported in Table~\ref{tab:storage-write} and Sections~\ref{sec:results:storage} and~\ref{sec:results:serialization}.

% Place any remaining Walker2d figures before System Benchmark Details.
\clearpage

%% file: 99-refs.bib
@misc{sqlite,
  author    = {{SQLite Development Team}},
  title     = {{SQLite}},
  url       = {https://www.sqlite.org/},
  note      = {Accessed 2026-09-13}
}

@misc{sqlar,
  author    = {{SQLite Development Team}},
  title     = {{SQLite Archive Files}},
  url       = {https://www.sqlite.org/sqlar.html},
  note      = {Accessed 2026-09-13}
}

@misc{msgpack,
  author    = {{MessagePack Project}},
  title     = {{MessagePack: It's like JSON, but fast and small}},
  url       = {https://msgpack.org/},
  note      = {Accessed 2026-09-13}
}

@misc{protobuf,
  author    = {{Google LLC}},
  title     = {{Protocol Buffers}},
  url       = {https://protobuf.dev/},
  note      = {Accessed 2026-09-13}
}

@misc{orjson,
  author    = {{orjson contributors}},
  title     = {{orjson: Fast, correct Python JSON library}},
  url       = {https://github.com/ijl/orjson},
  note      = {Accessed 2026-09-13}
}

@misc{python-pickle,
  author    = {{Python Software Foundation}},
  title     = {{pickle --- Python object serialization}},
  url       = {https://docs.python.org/3/library/pickle.html},
  note      = {Accessed 2026-09-13}
}

@article{numpy,
  author    = {Harris, Charles R. and Millman, K. Jarrod and
               van der Walt, St{\'e}fan J. and others},
  title     = {Array programming with {NumPy}},
  journal   = {Nature},
  volume    = {585},
  number    = {7825},
  pages     = {357--362},
  year      = {2020},
  doi       = {10.1038/s41586-020-2649-2}
}

@misc{mcp,
  author    = {{Anthropic}},
  title     = {{Model Context Protocol}},
  url       = {https://modelcontextprotocol.io},
  note      = {Accessed 2026-09-13}
}

@misc{sqlite-limits,
  author    = {{SQLite Development Team}},
  title     = {{Limits In SQLite}},
  url       = {https://www.sqlite.org/limits.html},
  note      = {Accessed 2026-09-13}
}


%% file: references_merged.bib
@misc{rit-rc-services,
  author    = {{Rochester Institute of Technology}},
  title     = {{Research Computing Services}},
  year      = {2019},
  publisher = {{Rochester Institute of Technology}},
  doi       = {10.34788/0S3G-QD15},
  url       = {https://doi.org/10.34788/0S3G-QD15},
  note      = {Accessed 2026-01-23}
}

@Misc{		  desell2019empirical,
  title		= {An Empirical Exploration of Deep Recurrent Connections and
		  Memory Cells Using Neuro-Evolution},
  author	= {Travis J. Desell and AbdElRahman A. ElSaid and Alexander
		  G. Ororbia},
  year		= {2019},
  howpublished	= {arXiv preprint arXiv:1909.09502},
  eprint	= {1909.09502},
  archiveprefix	= {arXiv},
  primaryclass	= {cs.NE}
}

@InProceedings{	  lyu2021experimental,
  title		= {An Experimental Study of Weight Initialization and
		  {Lamarckian} Inheritance on Neuroevolution},
  author	= {Lyu, Zimeng and ElSaid, AbdElRahman and Karns, Joshua and
		  Mkaouer, Mohamed and Desell, Travis},
  booktitle	= {Applications of Evolutionary Computation (EvoApplications
		  2021)},
  series	= {Lecture Notes in Computer Science},
  volume	= {12694},
  pages		= {584--600},
  publisher	= {Springer},
  year		= {2021},
  doi		= {10.1007/978-3-030-72699-7_37}
}

@InProceedings{	  lyu2021improving,
  title		= {Improving Distributed Neuroevolution Using Island
		  Extinction and Repopulation},
  author	= {Lyu, Zimeng and Karns, Joshua and ElSaid, AbdElRahman and
		  Mkaouer, Mohamed and Desell, Travis},
  booktitle	= {Applications of Evolutionary Computation (EvoApplications
		  2021)},
  series	= {Lecture Notes in Computer Science},
  volume	= {12694},
  pages		= {568--583},
  publisher	= {Springer},
  year		= {2021},
  doi		= {10.1007/978-3-030-72699-7_36}
}

@Article{	  mpi_1,
  author	= {Dalcin, Lisandro and Fang, Yao-Lung L.},
  journal	= {Computing in Science \& Engineering},
  title		= {mpi4py: Status Update After 12 Years of Development},
  year		= {2021},
  volume	= {23},
  number	= {4},
  pages		= {47-54},
  doi		= {10.1109/MCSE.2021.3083216}
}

@InProceedings{	  ororbia2019investigating,
  title		= {Investigating recurrent neural network memory structures
		  using neuro-evolution},
  author	= {Ororbia, Alexander and ElSaid, AbdElRahman and Desell,
		  Travis},
  booktitle	= {Proceedings of the Genetic and Evolutionary Computation
		  Conference},
  pages		= {446--455},
  year		= {2019}
}


%% file: refs_ppsn.bib
@article{sim2019expressibility,
  title={Expressibility and entangling capability of parameterized quantum circuits for hybrid quantum-classical algorithms},
  author={Sim, Sukin and Johnson, Peter D and Aspuru-Guzik, Al{\'a}n},
  journal={Advanced Quantum Technologies},
  volume={2},
  number={12},
  pages={1900070},
  year={2019},
  publisher={Wiley Online Library}
}

@inproceedings{kar2026investigating,
  title={Investigating quantum circuit designs using neuro-evolution},
  author={Kar, Devroop and Krutz, Daniel and Desell, Travis},
  booktitle={Proceedings of the Genetic and Evolutionary Computation Conference Companion},
  pages={541--544},
  year={2026}
}

@inproceedings{thakur2023efficient,
  title={Efficient Neuroevolution Using Island Repopulation and Simplex Hyperparameter Optimization},
  author={Thakur, Aditya Shankar and Awari, Akshar Bajrang and Lyu, Zimeng and Desell, Travis},
  booktitle={2023 IEEE Symposium Series on Computational Intelligence (SSCI)},
  pages={1837--1842},
  year={2023},
  organization={IEEE}
}

@article{stanley2002evolving,
  title={Evolving neural networks through augmenting topologies},
  author={Stanley, Kenneth O and Miikkulainen, Risto},
  journal={Evolutionary computation},
  volume={10},
  number={2},
  pages={99--127},
  year={2002},
  publisher={MIT Press}
}

@article{du2022quantum,
  title={Quantum circuit architecture search for variational quantum algorithms},
  author={Du, Yuxuan and Huang, Tao and You, Shan and Hsieh, Min-Hsiu and Tao, Dacheng},
  journal={npj Quantum Information},
  volume={8},
  number={1},
  pages={62},
  year={2022},
  publisher={Nature Publishing Group UK London}
}

@article{hubregtsen2021evaluation,
  title={Evaluation of parameterized quantum circuits: on the relation between classification accuracy, expressibility, and entangling capability},
  author={Hubregtsen, Thomas and Pichlmeier, Josef and Stecher, Patrick and Bertels, Koen},
  journal={Quantum Machine Intelligence},
  volume={3},
  number={1},
  pages={9},
  year={2021},
  publisher={Springer}
}

@inproceedings{ding2022evolutionary,
  title={Evolutionary quantum architecture search for parametrized quantum circuits},
  author={Ding, Li and Spector, Lee},
  booktitle={Proceedings of the Genetic and Evolutionary Computation Conference Companion},
  pages={2190--2195},
  year={2022}
}

@article{mcclean2018barren,
  title={Barren plateaus in quantum neural network training landscapes},
  author={McClean, Jarrod R and Boixo, Sergio and Smelyanskiy, Vadim N and Babbush, Ryan and Neven, Hartmut},
  journal={Nature communications},
  volume={9},
  number={1},
  pages={4812},
  year={2018},
  publisher={Nature Publishing Group UK, London}
}

@article{cerezo2021cost,
  title={Cost function dependent barren plateaus in shallow parametrized quantum circuits},
  author={Cerezo, Marco and Sone, Akira and Volkoff, Tyler and Cincio, Lukasz and Coles, Patrick J},
  journal={Nature communications},
  volume={12},
  number={1},
  pages={1791},
  year={2021},
  publisher={Nature Publishing Group UK, London}
}

@inproceedings{kolle2025evaluating,
  title={Evaluating mutation techniques in genetic-algorithm-based quantum circuit synthesis},
  author={K{\"o}lle, Michael and Bintener, Tom and Zorn, Maximilian and Stenzel, Gerhard and S{\"u}nkel, Leo and Gabor, Thomas and Linnhoff-Popien, Claudia},
  booktitle={Proceedings of the Genetic and Evolutionary Computation Conference},
  pages={907--915},
  year={2025}
}

@inproceedings{sunkel2025quantum,
  title={Quantum circuit construction and optimization through hybrid evolutionary algorithms},
  author={S{\"u}nkel, Leo and Altmann, Philipp and K{\"o}lle, Michael and Stenzel, Gerhard and Gabor, Thomas and Linnhoff-Popien, Claudia},
  booktitle={Proceedings of the Genetic and Evolutionary Computation Conference},
  pages={934--942},
  year={2025}
}

@inproceedings{giovagnoli2023qneat,
  title={Qneat: Natural evolution of variational quantum circuit architecture},
  author={Giovagnoli, Alessandro and Tresp, Volker and Ma, Yunpu and Schubert, Matthias},
  booktitle={Proceedings of the Companion Conference on Genetic and Evolutionary Computation},
  pages={647--650},
  year={2023}
}

@article{li2023eqnas,
  title={EQNAS: Evolutionary quantum neural architecture search for image classification},
  author={Li, Yangyang and Liu, Ruijiao and Hao, Xiaobin and Shang, Ronghua and Zhao, Peixiang and Jiao, Licheng},
  journal={Neural Networks},
  volume={168},
  pages={471--483},
  year={2023},
  publisher={Elsevier}
}

@article{ding2023multi,
  title={Multi-objective evolutionary architecture search for parameterized quantum circuits},
  author={Ding, Li and Spector, Lee},
  journal={Entropy},
  volume={25},
  number={1},
  pages={93},
  year={2023},
  publisher={MDPI}
}

@article{zhang2022differentiable,
  title={Differentiable quantum architecture search},
  author={Zhang, Shi-Xin and Hsieh, Chang-Yu and Zhang, Shengyu and Yao, Hong},
  journal={Quantum Science \& Technology},
  volume={7},
  number={4},
  pages={045023},
  year={2022},
  publisher={IOP Publishing}
}

@inproceedings{wu2023quantumdarts,
  title={Quantumdarts: differentiable quantum architecture search for variational quantum algorithms},
  author={Wu, Wenjie and Yan, Ge and Lu, Xudong and Pan, Kaisen and Yan, Junchi},
  booktitle={International conference on machine learning},
  pages={37745--37764},
  year={2023},
  organization={PMLR}
}

@article{schuld2021effect,
  title={Effect of data encoding on the expressive power of variational quantum-machine-learning models},
  author={Schuld, Maria and Sweke, Ryan and Meyer, Johannes Jakob},
  journal={Physical Review A},
  volume={103},
  number={3},
  pages={032430},
  year={2021},
  publisher={APS}
}
